\documentclass{article}
\usepackage{iclr2027_conference,times}

\usepackage{amsmath}
\usepackage{amsthm}
\usepackage{amssymb}
\usepackage{amsfonts}
\usepackage{graphicx}
\usepackage{booktabs}
\usepackage{array}
\usepackage{tabularx}
\usepackage{multirow}
\usepackage{makecell}
\usepackage{caption}
\usepackage{hyperref}
\usepackage{url}
\usepackage{graphicx}
\usepackage{booktabs}
\usepackage{wrapfig}
\usepackage{capt-of}

\graphicspath{{imgs/}}
\newcolumntype{Y}{>{\centering\arraybackslash}X}
\newcolumntype{C}[1]{>{\centering\arraybackslash}p{#1}}
\newtheorem{lemma}{Lemma}
\newtheorem{proposition}{Proposition}
\newtheorem{corollary}{Corollary}
\newtheorem{definition}{Definition}

\title{Contrastive Learning via Geometric Variational Analysis of Score Landscapes}
\author{%
  \textbf{Weikun Zhou\textsuperscript{1,2,3}} \quad
  \textbf{Haiqing Fu\textsuperscript{1,2,3}} \quad
  \textbf{Yu Zang\textsuperscript{1,2,3\textdagger}} \quad
  \textbf{Lin Xie\textsuperscript{1,2,3}} \quad
  \textbf{Jinliang Lin\textsuperscript{1}} \\
  \textbf{Jinyu Zhang\textsuperscript{1,2,3}} \quad
  \textbf{Sheng Ao\textsuperscript{1,2,3}} \quad
  \textbf{Weiquan Liu\textsuperscript{1,2,4}} \quad
  \textbf{Zhiming Luo\textsuperscript{1}} \quad
  \textbf{Cheng Wang\textsuperscript{1,2,3}} \\
  {\normalfont\small \textsuperscript{1}Fujian Key Laboratory of Urban Intelligent Sensing and Computing,} 
  {\normalfont\small Xiamen University, China} \\
  {\normalfont\small \textsuperscript{2}Key Laboratory of Multimedia Trusted Perception and Efficient Computing,} 
  {\normalfont\small Xiamen University, China} \\
  {\normalfont\small \textsuperscript{3}The Belt and Road Research Institute, Xiamen University, China} \\
  {\normalfont\small \textsuperscript{4}College of Computer Engineering, Jimei University, China} \\
  {\normalfont\small\texttt{zhouweikun@stu.xmu.edu.cn \quad zangyu7@xmu.edu.cn}}
}

\iclrfinalcopy 

\begin{document}

\maketitle
\lhead{} 

\vspace{-4pt} 

\begin{abstract}
\vspace{-3pt} 
We study contrastive learning in tasks where predictions are selected from a learned score landscape and correctness is defined by task-specific tolerances. We develop a geometric bridge from these tolerances to parameter-space learning directions, providing a task-derived reference for evaluating comparison-based updates. Specifically, we quantify the extent of acceptable hypotheses that outrank all unacceptable alternatives, turning the model’s realization of task tolerance into a regional objective. Applying Hadamard’s first-variation formula, we derive the steepest direction for first-order regional expansion and connect it to the direction governing region formation. These directions allow the task utility of individual training comparisons and their aggregation by contrastive losses to be assessed within a common framework. Empirical analyses on real-world datasets support the theoretical predictions and link regional expansion to improved task performance. Together, these results establish a geometric bridge between contrastive learning updates and task-defined regions of correct prediction.
\end{abstract}

\section{Introduction}
\label{sec:introduction}
Consider a score-based prediction task in which a model parameterized by
$\theta$ assigns a score $F_\theta(x,y)$ to each candidate hypothesis
$y\in\mathcal Y$ for an input $x$
\cite{lecun2006tutorial,tsochantaridis2005large}.
Fixing $x$ yields the score landscape
$F_\theta(x,\cdot):\mathcal Y\rightarrow\mathbb R$,
with prediction
$\hat y=\arg\max_{y\in\mathcal Y}F_\theta(x,y)$.

Across many score-based prediction tasks, candidate outputs are commonly evaluated according to task-specific criteria rather than exact equality to a nominal target
\cite{Taskar2003MaxMarginMN,sattler2018benchmarking}.
We denote the resulting set of valid hypotheses by the
\emph{acceptable region} $\mathcal G\subseteq\mathcal Y$.
Under the argmax rule, correct selection requires that at least one hypothesis in $\mathcal G$ outrank the competing hypotheses outside it.

This set-valued notion of correctness extends the large-margin view of
comparing a target output against competing outputs
\cite{tsochantaridis2005large}.
For each acceptable hypothesis $y\in\mathcal G$, its
\emph{competitive margin} therefore can be defined as
$
m_\theta(y)
=
F_\theta(x,y)
-
\sup_{z\in\mathcal Y\setminus\mathcal G}F_\theta(x,z).
$
A positive competitive margin means that $y$ itself outranks every
unacceptable hypothesis.
This induces the \emph{winning region}
$
\mathcal R_\theta
=
\{y\in\mathcal G:m_\theta(y)>0\},
$
the subset of task-valid hypotheses that are actually competitive under the
current score landscape.

Two models may therefore both rank the nominal ground-truth hypothesis
correctly, yet induce substantially different winning regions, with
$\mathcal R_\theta$ covering a large portion of $\mathcal G$ in one
landscape but only a small neighborhood around the nominal state in the
other.
This distinction shifts the task objective from merely making the nominal
hypothesis win to enlarging the portion of the acceptable region that remains
competitive against unacceptable alternatives, an extent quantified by the
\emph{winning-region measure}
$W_\theta:=\mu(\mathcal R_\theta)$,
where $\mu$ is a reference measure over the hypothesis domain.
This makes explicit the dependency
$\theta
\rightarrow
F_\theta(x,\cdot)
\rightarrow
m_\theta
\rightarrow
\mathcal R_\theta
\rightarrow
W_\theta$. \citep{rumelhart1986learning}

Contrastive learning provides a practical mechanism for shaping the landscape
$F_\theta(x,\cdot)$ by constructing updates to $\theta$ from sampled
comparisons between an acceptable hypothesis and a competing hypothesis
outside the acceptable region
\cite{hadsell2006dimensionality,schroff2015facenet,
song2016deep,sohn2016improved,oord2018infonce}.
Each comparison contributes a parameter-space update direction, while
sampling and mining select comparisons, and contrastive losses weight their
directions in the model update
\cite{wu2017sampling,wang2019multisimilarity,sun2020circle}.
These mechanisms operate on comparison-level quantities, whereas the task
objective considered here is the regional quantity $W_\theta$.
Because all comparison directions act through the shared parameters $\theta$,
the effect of an individual direction is generally not confined to the
hypotheses in that comparison: it can alter scores elsewhere in the landscape
and interact with the effects of other comparisons.
Consequently, comparisons with similar pairwise violations need not induce
similar changes in the winning region.

In this work, we shift the analysis from comparison-level scalars to
parameter-space directions, asking \emph{which directions produce favorable
first-order changes in the task quantity $W_\theta$.}
Our insight is that, once a winning region exists, its
extent need not change solely through an increase in competitive height.
The same change in $W_\theta$ may arise from variations in the local width,
curvature, or more general shape of the competitive landscape.
Despite these different deformation modes, their first-order effect on
winning-region extent is governed by the motion of the competitive boundary.
Motivated by this insight, we introduce boundary variation as the
geometric interface between parameter-space updates and task-level changes in
$W_\theta$
\cite{delfour2011shapes,jp1992introduction}.
This allows different landscape deformations to be evaluated through a common
first-order task quantity.
Among parameter-space directions of equal magnitude, the direction producing
the largest first-order increase in $W_\theta$ then defines the
task-optimal direction for region expansion.

Building on these views, we develop a geometric framework that connects contrastive learning updates to downstream task geometry, with three main components:
\textbf{(1)} We formulate downstream task tolerance geometrically over the hypothesis space, representing correct prediction through the region in which acceptable hypotheses outperform competing alternatives and using its formation and extent to characterize how the score landscape realizes task tolerance.
\textbf{(2)} We derive first-order task-optimal directions in parameter space
from the winning-region geometry, using boundary variation to characterize
the direction of maximal first-order expansion of an existing winning region
and competitive-height variation to characterize its formation counterpart.
\textbf{(3)} Based on these task-optimal directions, we formulate task utility as a common reference for evaluating individual comparison directions, their loss-dependent aggregation, and the relation between comparison hardness and downstream task utility.
In this work, we use visual localization as the primary empirical setting, where task-defined pose tolerances naturally induce a set of valid hypotheses and therefore provide a concrete setting for studying winning-region geometry.

\section{Background}
\paragraph{Score-based hypothesis selection under task tolerance.}
Many prediction problems can be expressed as hypothesis selection over a
learned score landscape ~\citep{lecun2006tutorial,florence2022implicit,murphy2021implicit}. Given an input \(x\), a model assigns scores over a hypothesis space \(\mathcal Y\), and prediction is obtained by selecting or searching for a high-scoring hypothesis. This formulation appears in retrieval and localization as well as energy- or probability-field models such as IBC \citep{florence2022implicit} and Implicit-PDF \citep{murphy2021implicit}. Prior work studies learning and representing such score landscapes \citep{lecun2006tutorial,florence2022implicit,murphy2021implicit}, while related theoretical work analyzes random search and bandit learning in metric measure spaces \citep{han2023random}. In many downstream tasks, however, correctness does not correspond to a unique hypothesis: a set of nearby states may satisfy the task tolerance \citep{deuser2023sample4geo}. This changes the relevant geometric object from a single maximizer to the behavior of the landscape over a task-defined acceptable set \(\mathcal G\).

\paragraph{Geometry of task tolerance.}
Task tolerance turns correctness from a pointwise condition into a regional one: predictions should remain valid over a set of admissible hypotheses rather than only at a nominal target.
Robust representation learning provides one established way to operationalize such regional correctness: it first specifies a set of admissible perturbations and then encourages the learned prediction or representation to remain valid throughout that set ~\cite{madry2017towards,tsipras2018robustness,cohen2019certified}.
Viewed through our score-landscape formulation, both perspectives share the goal of making task-valid hypotheses within $\mathcal G$ outrank hypotheses outside the acceptable region.
The key difference is that robust representation learning typically seeks to enforce this condition throughout the prescribed region, corresponding to the full-coverage case $\mathcal R_\theta=\mathcal G$.
Our formulation, by contrast, treats the winning region as a model-dependent subset of the acceptable region,
$\mathcal R_\theta\subseteq\mathcal G$,
and studies its expansion toward this full-coverage limit.
To characterize this expansion, we draw on level-set geometry and shape
calculus. Since $\mathcal G$ is fixed while the model-induced
$\mathcal R_\theta$ varies with the score landscape, parameter updates move
its interior competitive boundary $\Gamma_\theta$.
Classical shape-variation results relate this boundary motion to the
first-order change of regional measure through boundary integrals ~\citep{delfour2011shapes,jp1992introduction}.
We use this machinery to connect parameter-space learning directions to
winning-region variation.

\paragraph{Contrastive Learning as Geometric Landscape Shaping.}
The contrastive objectives considered here build on pairwise, triplet, and
multi-sample comparisons from contrastive learning
\citep{hadsell2006dimensionality,schroff2015facenet,
song2016deep,sohn2016improved}.
InfoNCE is one such objective that contrasts a positive against sampled
negatives \citep{oord2018infonce}.
A substantial line of work has therefore focused on selecting informative
comparisons through sampling or hard-example mining
\citep{schroff2015facenet,wu2017sampling}, and on assigning comparison-dependent
weights according to quantities such as similarity, violation, or hardness
\citep{wang2019multisimilarity,sun2020circle}.
From a geometric perspective, these mechanisms can be interpreted as
comparison-level prescriptions for which relative score differences should be
increased or decreased.
Such prescriptions characterize how individual comparisons shape local score
relations, but do not determine how favorable the resulting parameter-space
directions are for the downstream task.
This leaves a gap between comparison-level importance, as encoded by
similarity, violation, or hardness, and the task-level utility of the
corresponding update directions.
Our analysis makes this distinction explicit through winning-region geometry.

\section{From Winning-Region Extent to Task Performance}
\label{sec:why_region_matters}

\begin{figure}[!htbp]
    \centering
    \includegraphics[width=0.8\linewidth]{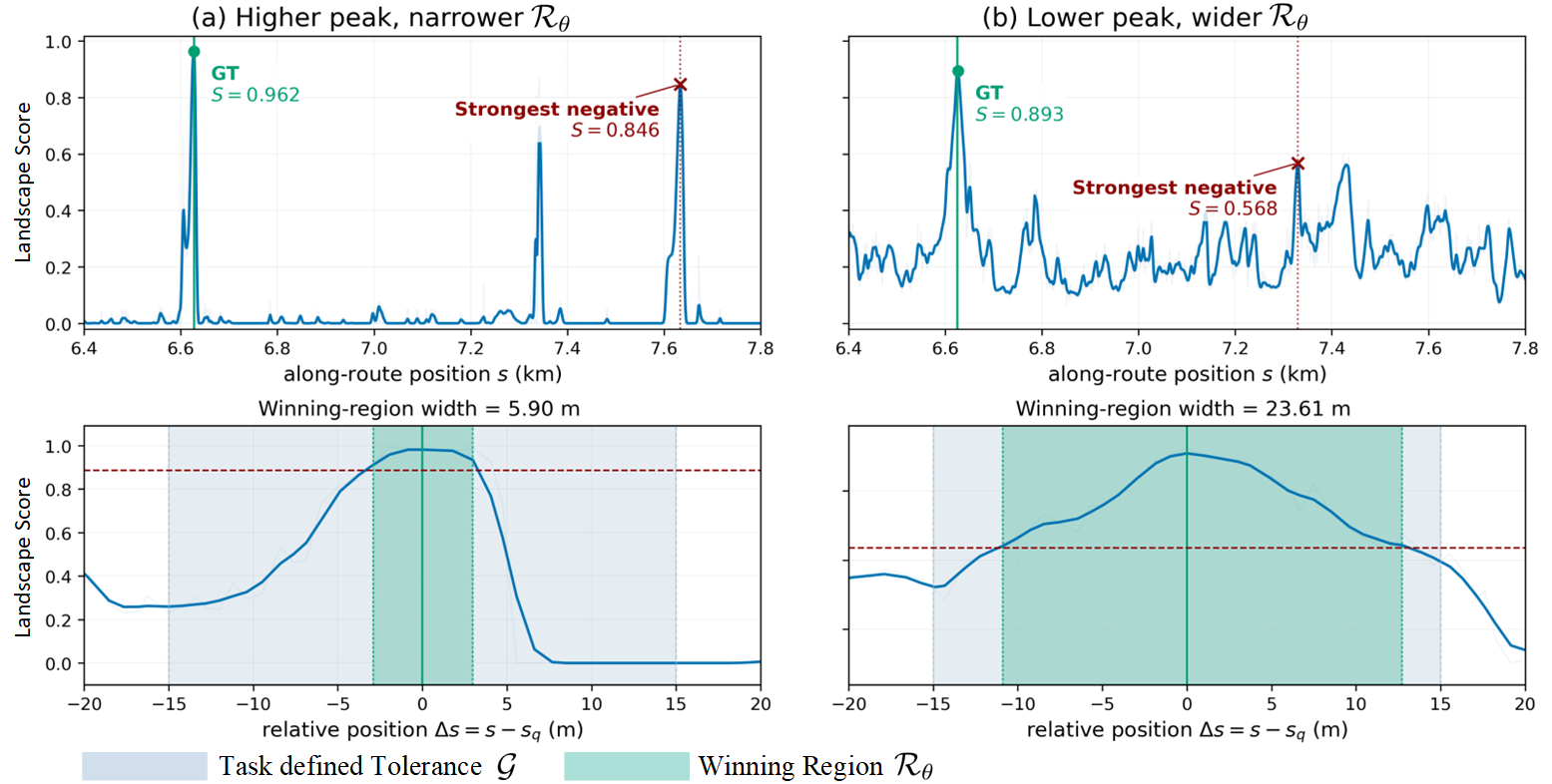}
    \caption{
        \textbf{Why winning-region extent matters.}
A higher ground-truth peak need not yield a wider winning
region $\mathcal R_\theta$ (green shading).
The wider winning region in (b) covers more of the acceptable
region, allowing more task-valid hypotheses to outrank all
unacceptable alternatives.
    }
    \label{fig:why_winning_region_matters}
\end{figure}

\begin{wraptable}{r}{0.48\textwidth}
    \vspace{-12pt}
    \centering
    \captionsetup{skip=4pt}
    \caption{
    Retrieval performance across winning-region regimes.
    }
    \label{tab:winning_region_regimes}
    \small
    \setlength{\tabcolsep}{3pt}
    \begin{tabular}{lccc}
        \toprule
         & $D_W$ (m) & $P_{\mathrm{hit}}$ (\%) & R@1 (\%) \\
        \midrule
        G1 & 1.98 & 44.64 & 50.23 \\
        G2 & 4.52 & 67.04 & 78.97 \\
        G3 & 7.28 & 81.64 & 92.99 \\
        G4 & 8.27 & 84.43 & 93.69 \\
        \bottomrule
    \end{tabular}
    \vspace{-8pt}
\end{wraptable}

In practical score-based prediction, the hypothesis evaluated at inference is
generally only an approximation to the underlying continuous state.
For example, retrieval and localization operate over discretized reference
sets or finite proposal sets, so the available hypotheses need not contain the exact ground-truth state.
We now ask how the winning-region extent translates into task performance
under such hypothesis approximation.

Finite hypothesis sampling provides a tractable setting in which this relationship can be quantified.
For a candidate set
$
\mathcal C_B=\{Y_b\}_{b=1}^B
$
of size $B$, with $Y_b\overset{\mathrm{i.i.d.}}{\sim}\pi$, define the
finite-set prediction as
$
\hat y_B=\arg\max_{y\in\mathcal C_B}F_\theta(x,y).
$
With $W_\theta^\pi:=\pi(\mathcal R_\theta)$, the probability that at least one candidate falls inside the winning region is
\begin{equation}
    P_{\mathrm{hit}}(B)
    =
    \Pr(\mathcal C_B\cap\mathcal R_\theta\neq\varnothing)
    =
    1-\left(1-W_\theta^\pi\right)^B .
    \label{eq:hit_probability}
\end{equation}
Since any hypothesis in $\mathcal R_\theta$ is task-valid and outperforms all
unacceptable hypotheses, hitting $\mathcal R_\theta$ is sufficient for correct
finite-set selection. Therefore, $P_{\mathrm{hit}}(B)$ provides a lower bound
on the task-success probability,
$\Pr(\hat y_B\in\mathcal G)\ge P_{\mathrm{hit}}(B)$,
and, for fixed $B$, this lower bound increases monotonically with
$W_\theta^\pi$. 
Figure~\ref{fig:why_winning_region_matters} illustrates this relationship geometrically.

We empirically examine this relation in a one-dimensional visual localization
setting. For each query, we measure the winning-region extent, the corresponding hitting probability, and Recall@1, and group the queries into four data-driven regimes according to winning-region extent.
The resulting statistics are reported in
Table~\ref{tab:winning_region_regimes}.

\section{Geometric Variation of Competitive Tolerance}

\subsection{First-Order Variation of Competitive Tolerance}
\label{sec:first_order_tolerance}
For an existing winning region, the first-order variation of its measure is governed by the motion of its interior boundary. Classical shape calculus expresses such regional variation through the normal displacement of the moving boundary \citep{delfour2011shapes,jp1992introduction}.
In our setting, this boundary is the zero level set of the competitive
margin,
\begin{equation}
\Gamma_\theta
=
\{y\in\operatorname{int}\mathcal G:m_\theta(y)=0\},
\end{equation}
which we refer to as the \emph{competitive boundary}.
Under the standard regularity condition
$\nabla_y m_\theta(y)\neq 0$ on $\Gamma_\theta$,
its motion can be related to parameter-induced changes of $m_\theta$ through
standard level-set kinematics \citep{sethian1999level,osher1988fronts}.
The precise regularity conditions are stated in
Appendix~\ref{app:regularity}.

\begin{lemma}[Level-set boundary displacement]
\label{lem:boundary_displacement}
For $y\in\Gamma_\theta$, let $\delta m_\theta(y)$ denote the
parameter-induced first-order change of the competitive margin at the fixed
hypothesis $y$, and let $\delta r(y)$ denote the resulting signed outward
normal displacement of the competitive boundary.
The former describes the local change of the competitive landscape, while
the latter describes the corresponding geometric motion of its zero level
set.
Standard level-set kinematics relates the two quantities by
\begin{equation}
\delta r(y)
=
\frac{\delta m_\theta(y)}
{\|\nabla_y m_\theta(y)\|}.
\label{eq:boundary_displacement}
\end{equation}
\end{lemma}

\begin{proof}
Using
$n_{\mathrm{out}}=-\nabla_y m_\theta/\|\nabla_y m_\theta\|$,
the first-order variation of the zero-level condition directly gives
$\delta r(y)=\delta m_\theta(y)/\|\nabla_y m_\theta(y)\|$.
A complete derivation is given in Appendix~\ref{app:first-variation}.
\end{proof}

Equation~\eqref{eq:boundary_displacement} shows that a margin variation \(\delta m_\theta(y)\) induces signed boundary motion, scaled by the inverse local spatial margin slope \(1/\|\nabla_y m_\theta(y)\|\). The task quantity \(W_\theta\), however, depends on the aggregate effect of these local displacements over the entire competitive boundary \(\Gamma_\theta\).

\begin{proposition}[First-order variation of the winning-region measure]
\label{prop:winning_region_variation}
Let the reference measure $\mu$ admit a local density $\rho(y)$.
For a signed normal displacement $\delta r(y)$ of the competitive boundary,
the Hadamard variation formula 
gives
$
\delta W_\theta
=
\int_{\Gamma_\theta}
\rho(y)\,\delta r(y)\,dS(y).
$
Combining this relation with
Lemma~\ref{lem:boundary_displacement} yields
\begin{equation}
\delta W_\theta
=
\int_{\Gamma_\theta}
\frac{\delta m_\theta(y)}
{\|\nabla_y m_\theta(y)\|}
\,\rho(y)\,dS(y).
\label{eq:winning_region_measure_variation}
\end{equation}
\end{proposition}

\begin{proof}
The first identity is the standard Hadamard variation of a domain integral
\citep{delfour2011shapes,jp1992introduction}.
Substituting the level-set displacement
in Eq.~\eqref{eq:boundary_displacement} gives
Eq.~\eqref{eq:winning_region_measure_variation}.
\end{proof}

Equation~\eqref{eq:winning_region_measure_variation} weights local
margin changes by $\rho(y)/\|\nabla_y m_\theta(y)\|$.
Thus, equal margin improvements over boundary patches of equal surface
measure can contribute differently to winning-region expansion,
depending on the reference density and local spatial margin slope.
Learning acts through a shared parameter perturbation $\delta\theta$,
which couples these local margin changes through
$
\delta m_\theta(y)
=
\langle \nabla_\theta m_\theta(y),\delta\theta\rangle.
$
Substituting this relation into
Eq.~\eqref{eq:winning_region_measure_variation}
yields the corresponding parameter-space gradient.

\begin{corollary}[Parameter-space gradient of the winning-region measure]
\label{cor:winning_region_gradient}
The gradient of the winning-region measure is
\begin{equation}
\nabla_\theta W_\theta
=
\int_{\Gamma_\theta}
\frac{\nabla_\theta m_\theta(y)}
{\|\nabla_y m_\theta(y)\|}
\,\rho(y)\,dS(y).
\label{eq:winning_region_gradient}
\end{equation}
\end{corollary}

When nonzero, $\nabla_\theta W_\theta$ defines the direction of
steepest first-order expansion under a fixed Euclidean update norm.
It therefore provides a task-optimal reference for evaluating
comparison-induced learning directions.

\subsection{Task Utility of Training Comparisons}
The previous section established $\nabla_\theta W_\theta$
as the task-optimal direction for expanding the winning region.
Contrastive learning constructs parameter updates from
sampled positive--negative comparisons.
This raises a natural question:
\emph{how strongly does the update induced by a particular
training comparison expand or contract the winning region?}

\paragraph{Comparison-induced direction.}
In the score-landscape framework, a training comparison pairs
an acceptable hypothesis $y^+\in\mathcal G$ with a sampled
competitor $y_i^-\in\mathcal Y\setminus\mathcal G$ for the
same input $x$.
A contrastive objective encourages the acceptable hypothesis to
receive a higher score than its competitor.
Writing their scores as
$s^+=F_\theta(x,y^+)$ and $s_i^-=F_\theta(x,y_i^-)$,
the ranking violation of comparison $i$ is commonly expressed
through the score difference
$
d_i = s_i^- - s^+,
$
which we refer to as the comparison deficit.
A larger deficit indicates a harder comparison, with $d_i>0$
corresponding to a ranking violation.
Reducing this deficit induces the parameter-space
descent direction
$
-\nabla_\theta d_i
=
\nabla_\theta s^+
-
\nabla_\theta s_i^-.
$

Geometrically, \(d_i\) specifies a sampled relative-height correction, while \(-\nabla_\theta d_i\) specifies the parameter-space direction through which this correction deforms the score landscape. Its task effect therefore should be evaluated against the boundary-derived gradient \(\nabla_\theta W_\theta\).

\begin{definition}[Boundary-derived task utility]
\label{def:expansion_utility}
Under the preceding regularity conditions, the task utility
of comparison $i$ for winning-region expansion is its
first-order contribution to the winning-region measure
along the induced direction $-\nabla_\theta d_i$:
\begin{equation}
u_i^{\mathrm{exp}}
:=
\left\langle
\nabla_\theta W_\theta,\,
-\nabla_\theta d_i
\right\rangle
=
\int_{\Gamma_\theta}
\frac{
\left\langle
\nabla_\theta m_\theta(y),\,
-\nabla_\theta d_i
\right\rangle
}{
\|\nabla_y m_\theta(y)\|
}
\,\rho(y)\,dS(y).
\label{eq:expansion_utility}
\end{equation}
\end{definition}

The boundary form explains how improving a sampled score
difference translates into regional gain.
At each boundary point, the comparison-induced margin response
$\langle\nabla_\theta m_\theta(y),-\nabla_\theta d_i\rangle$
drives a normal displacement; weighting by
$\rho(y)/\|\nabla_y m_\theta(y)\|$ and integrating gives
the net contribution to winning-region expansion.
For a step $\delta\theta_i=-\eta\nabla_\theta d_i$
with $\eta>0$, this contribution determines
$W_{\theta+\delta\theta_i}-W_\theta
=\eta u_i^{\mathrm{exp}}+o(\eta)$.
Positive utility therefore indicates net expansion to first
order, while negative utility indicates contraction.

\paragraph{Loss as comparison allocation.}
A differentiable contrastive loss $L$ acting on the sampled deficits
assigns each comparison a gradient weight
$w_i=\partial L/\partial d_i$, producing the descent direction
$-\nabla_\theta L=\sum_i w_i(-\nabla_\theta d_i)$.
The loss thus constructs its update by allocating weight across
comparison-induced directions, whose task effects are measured
by the boundary-derived utilities.

To distinguish the effect of the total comparison weight from
that of its allocation, suppose $w_i\geq 0$ and let
$\lambda=\sum_i w_i>0$.
The normalized weights $q_i=w_i/\lambda$, satisfying
$\sum_i q_i=1$, describe how this total weight is distributed.
For a gradient step $\delta\theta=-\eta\nabla_\theta L$
with step size $\eta>0$, the first-order task response is
\begin{equation}
W_{\theta+\delta\theta}-W_\theta
=
\eta\lambda\sum_i q_i\,u_i^{\mathrm{exp}}
+
o(\eta).
\label{eq:loss_weighted_expansion_utility}
\end{equation}

A loss can therefore be decomposed into how much comparison weight it supplies and how that weight is allocated across the available comparison directions: \(\lambda\) specifies the total comparison weight, while \(q_i\) specifies its normalized allocation; the resulting \(\sum_i q_i u_i\) is the allocation-weighted average task utility. 
Task utility thus provides the task-side reference for evaluating how effectively a loss distributes its training signal.

\subsection{Boundary Contraction and the Formation Limit}
\label{sec:formation_expansion}
\paragraph{Height dominance in the vanishing-region limit.}
The preceding analysis provides a task direction and utility
for an existing winning region with $W_\theta>0$.
When the region is empty, its measure is locally constant
away from the formation threshold and cannot distinguish
updates that promote its emergence.
The limit $W_\theta\to0^+$ provides a geometric reference
for extending the analysis to this missing regime.

To characterize this limit, let
$m_\theta^\star=\sup_{y\in\mathcal G}m_\theta(y)$ denote
the maximum competitive margin, or \emph{competitive height}.
Under the isolated-birth conditions below,
$m_\theta^\star>0$ corresponds to a positive winning-region
measure, while $m_\theta^\star\leq0$ corresponds to an empty
region; crossing zero marks \emph{region formation}.
Suppose the region approaches an isolated birth at a unique,
nondegenerate interior maximizer $p$, with
$H_\theta:=-\nabla_y^2m_\theta(p)\succ0$.
Under the regularity conditions detailed in the appendix,
the two-dimensional local geometry gives
\begin{equation}
W_\theta
\approx
\mathcal S_\theta m_\theta^\star,
\qquad
\mathcal S_\theta
=
\frac{2\pi\rho(p)}{\sqrt{\det H_\theta}},
\label{eq:height_shape_relation}
\end{equation}
where $\mathcal S_\theta$ describes how local curvature
and reference density convert competitive height into
regional extent.
The corresponding parameter response is
\begin{equation}
\nabla_\theta W_\theta
\approx
\mathcal S_\theta\nabla_\theta m_\theta^\star
+
m_\theta^\star\nabla_\theta\mathcal S_\theta.
\label{eq:height_shape_gradient}
\end{equation}
The first term is the \emph{height channel}, describing
growth through competitive-height variation under the
current shape; the second is the \emph{shape channel},
describing growth through changes in the geometry supporting
that height.
For example, reduced curvature can support a broader
winning region at the same competitive height.
As $m_\theta^\star\to0^+$, and hence $W_\theta\to0^+$,
the shape contribution becomes negligible relative to
the height contribution, provided the shape factor remains
positive and regular and the competitive-height gradient
does not vanish.
Consequently,
$\nabla_\theta W_\theta
\approx\mathcal S_\theta\nabla_\theta m_\theta^\star$:
near birth, the task-optimal expansion direction is
asymptotically aligned with the competitive-height direction.
The local asymptotic derivation and its extension to general
dimension are given in Appendix~\ref{app:formation-expansion}.

\paragraph{Height dominance identifies the limiting comparison.}
The dominant height channel has a direct comparison
interpretation.
Let $h=\arg\max_{z\in\mathcal Y\setminus\mathcal G}F_\theta(z)$
be the strongest unacceptable competitor.
Since $p$ is the best acceptable hypothesis,
$m_\theta^\star=F_\theta(p)-F_\theta(h)$.
When these optimizers are locally unique and the optimal
values are differentiable,
\begin{equation}
\nabla_\theta m_\theta^\star
=
\nabla_\theta F_\theta(p)
-
\nabla_\theta F_\theta(h)
=
-\nabla_\theta d_h,
\qquad
d_h:=F_\theta(h)-F_\theta(p).
\label{eq:formation_comparison_direction}
\end{equation}
Here, the score gradients are evaluated at fixed hypotheses.
Thus, the direction governing regional growth near birth
is exactly the descent direction of the comparison between
the best acceptable hypothesis and its strongest
unacceptable competitor.
For the fixed acceptable endpoint $p$, $h$ is the task-side
hardest negative.
Its relevance follows from height dominance: improving
this pair increases the competitive height that controls
leading-order regional growth.

\paragraph{Extension to the empty-region regime.}
Under continuous differentiability and a nonvanishing
competitive-height gradient near the threshold,
the limiting direction extends continuously to the
empty-region side.
When $m_\theta^\star<0$, $W_\theta$ is locally zero, and
Equation~\eqref{eq:height_shape_gradient} shows that
the task-side hardest comparison provides the steepest
first-order increase in competitive height, thereby driving
the landscape toward region formation.
We therefore identify $\nabla_\theta m_\theta^\star$ as the
task-optimal formation direction throughout the empty-region regime.

By the birth-limit relation established above, this formation direction
is also the height-dominated limit of the task-optimal expansion direction.
Accordingly, for bounded comparison gradients,
$u_i^{\mathrm{exp}}\approx
\mathcal S_\theta u_i^{\mathrm{form}}$
as $m_\theta^\star\to0^+$.
Beyond this limit, expansion additionally depends on the shape channel in
Equation~\eqref{eq:formation_comparison_direction}, so expansion utility reflects both competitive-height and shape variation of an existing region.
The envelope identity and the formation--expansion birth-limit analysis,
including its general-dimensional extension, are given in
Appendices~\ref{app:formation} and~\ref{app:formation-expansion},
respectively.

\subsection{Coarea Representation of Task Utility}
\label{sec:coarea_utility}
The remaining structural difference lies in the geometric factor \(\|\nabla_y m_\theta(y)\|^{-1}\), which has no explicit counterpart in the pointwise formation utility. Can this factor be absorbed into a representation that places formation and expansion on the same first-order footing? 
The Coarea formula provides such a representation.

\begin{lemma}[Coarea representation of expansion utility]
\label{lem:coarea_expansion_utility}
Under the regularity conditions of the zero-margin level set,
the boundary-defined expansion utility admits the equivalent
narrow-band representation
\begin{equation}
u_i^{\mathrm{exp}}
=
\lim_{b\to0^+}
\frac{1}{2b}
\int_{|m_\theta(y)|<b}
\rho(y)
\left\langle
\nabla_\theta m_\theta(y),
-\nabla_\theta d_i
\right\rangle
\,dy.
\label{eq:coarea_utility_continuous}
\end{equation}
\end{lemma}

The result follows directly from the Coarea formula; the derivation
and regularity conditions are given in Appendix~\ref{app:coarea}.
The factor $\|\nabla_y m_\theta(y)\|^{-1}$ in the boundary form is
not discarded by this transformation. Instead, it is absorbed into
the amount of hypothesis-space volume contained in the shrinking
margin band: flatter portions of the margin field occupy more
state-space volume and therefore contribute proportionally more to the integral.

\paragraph{Formal unification of formation and expansion.}
Crucially, the Coarea representation separates the two ingredients of expansion
utility in the same way as formation utility:
\begin{equation}
u_i^{(r)}
=
\left\langle
g_\theta^{(r)},
-\nabla_\theta d_i
\right\rangle,
\qquad
r\in\{\mathrm{form},\mathrm{exp}\},
\label{eq:unified_utility}
\end{equation}
with
\begin{equation}
g_\theta^{\mathrm{form}}
=
\nabla_\theta m_\theta^\star,
\qquad
g_\theta^{\mathrm{exp}}
=
\lim_{b\to0^+}
\frac{1}{2b}
\int_{|m_\theta(y)|<b}
\rho(y)\nabla_\theta m_\theta(y)
\,dy.
\label{eq:unified_task_direction}
\end{equation}
Here, $g_\theta^{(r)}$ is the task-side reference direction in regime $r$.
Formation uses the pointwise competitive-height sensitivity at the
maximal-margin hypothesis, whereas expansion uses its distributed counterpart
over the zero-margin neighborhood. In both regimes, the same comparison-induced
update direction, $-\nabla_\theta d_i$, is evaluated by its alignment with
the corresponding task-side direction.

\paragraph{Discrete computation.}
For a discretely sampled hypothesis space, the Coarea representation yields the
finite-band estimator
\begin{equation}
\widehat g_\theta^{\mathrm{exp}}
=
\frac{\Delta V}{2b}
\sum_{|m_\theta(y_k)|<b}
\rho(y_k)\nabla_\theta m_\theta(y_k),
\qquad
\widehat u_i^{\mathrm{exp}}
=
\left\langle
\widehat g_\theta^{\mathrm{exp}},
-\nabla_\theta d_i
\right\rangle,
\label{eq:coarea_discrete_estimator}
\end{equation}
where $b$ is the finite margin bandwidth and $\Delta V$ is the state-space
volume represented by each hypothesis under uniform discretization. For
nonuniform sampling, $\Delta V$ is replaced by the corresponding quadrature
weight.
This estimator avoids explicit reconstruction of $\Gamma_\theta$ and direct
evaluation of $\|\nabla_y m_\theta\|^{-1}$. The latter is represented implicitly
by the occupancy of the margin band: flatter portions of the margin field
occupy more state-space volume and therefore contribute more samples to the
aggregation.

\section{EXPERIMENTS}
\label{sec:experiments}
In this section, we empirically evaluate the theoretical analysis
and its implications for task performance.
Details of the datasets and experimental settings are provided
in Appendix~\ref{app:experimental_settings}.

\noindent
\begin{minipage}[t]{0.52 \textwidth}
    \vspace{0pt}
    \paragraph{Validation of the task gradient.}

    We first test whether the expansion direction $\nabla_\theta W_\theta$
    predicts finite changes in the winning-region measure.
    For updates with step size $\eta$ along this direction and
    its opposite, let $W^{+}$ and $W^{-}$ denote the recomputed measures
    and $W^{0}$ the measure before the update.
    Table~\ref{tab:e1_directional_consistency} reports the percentage of
    queries satisfying the weak ordering
    $W^{+}\geq W^{0}\geq W^{-}$ and its strict counterpart.
    As the step size $\eta$ increases, strict ordering becomes more pronounced,
    while weak ordering remains high despite occasional deviations,
    consistent with the local nature of the first-order prediction.
\end{minipage}
\hfill
\begin{minipage}[t]{0.45\textwidth}
    \vspace{0pt}
    \centering
    \captionof{table}{
        Directional consistency under finite-step updates.
        Values report the percentage of queries satisfying each
        ordering criterion.
    }
    \label{tab:e1_directional_consistency}
    \small
    \setlength{\tabcolsep}{2.5pt}
\begin{tabular}{@{}ll*{3}{>{\centering\arraybackslash}p{2.8em}}@{}}
        \toprule
        & & \multicolumn{3}{c}{Step size $\eta$} \\
        \cmidrule(l){3-5}
        Dataset
        & Order
        & $10^{-4}$
        & $10^{-3}$
        & $10^{-2}$ \\
        \midrule
        Zurich
        & Weak
        & 100.0 & 100.0 & 100.0 \\
        & Strict
        & 0.0 & 13.0 & 87.0 \\
        \addlinespace[1pt]
        Oxford
        & Weak
        & 100.0 & 99.7 & 95.0 \\
        & Strict
        & 0.2 & 15.2 & 80.6 \\
        \bottomrule
    \end{tabular}

\end{minipage}
\par\medskip

\begin{table}[!htbp]
    \centering
    \caption{
        Median relative change in winning-region measure (\%) after multi-step updates.
    }
    \label{tab:e2_multistep}
    \small
    \setlength{\tabcolsep}{3.2pt}
    \begin{tabular}{@{}lccccc@{}}
        \toprule
        Dataset
        & \shortstack{Task\\gradient}
        & \shortstack{Utility\\aligned}
        & \shortstack{Hardness\\aligned}
        & \shortstack{Utility\\reversed}
        & \shortstack{Opposite task\\gradient} \\
        \midrule

        Zurich
        & $\mathbf{+18.5}$
        & $+12.2$
        & $+7.5$
        & $-0.6$
        & $-18.6$ \\


        Oxford
        & $\mathbf{+38.7}$
        & $+25.9$
        & $+16.4$
        & $-1.8$
        & $-51.6$ \\

        \bottomrule
    \end{tabular}
\end{table}

\par\medskip
\noindent
\begin{minipage}[t]{0.52\textwidth}
\vspace{0pt}
\vspace{-1.5ex}

\paragraph{Validation of comparison allocation.}
Equation~\eqref{eq:loss_weighted_expansion_utility} predicts that,
for fixed comparisons and total weight, the task effect depends on
how the normalized allocation $q_i$ is distributed across comparison
utilities.
We test this by reassigning a fixed InfoNCE ~\citep{oord2018infonce} weight spectrum according
to task utility $u_i$, hardness $d_i$, or reversed utility, with the
task gradient and its opposite as references. 
Extending Table~\ref{tab:e1_directional_consistency}, we apply five
updates with $\eta=10^{-3}$.
Table~\ref{tab:e2_multistep} shows that
utility-aligned allocation consistently produces larger increases
in the winning-region measure than hardness-aligned allocation,
whereas reversing the utility ordering largely removes or reverses
the gain.
This directly verifies the allocation term
$\sum_i q_i u_i^{\mathrm{exp}}$ in
Eq.~\eqref{eq:loss_weighted_expansion_utility}.
Figure~\ref{fig:e2_multistep_trajectory} further shows that this
ordering persists over a longer 25-step trajectory.
\end{minipage}\hfill
\begin{minipage}[t]{0.45\textwidth}
    \vspace{0pt}
    \vspace{-9pt} 
    \centering
    \includegraphics[width=\linewidth]{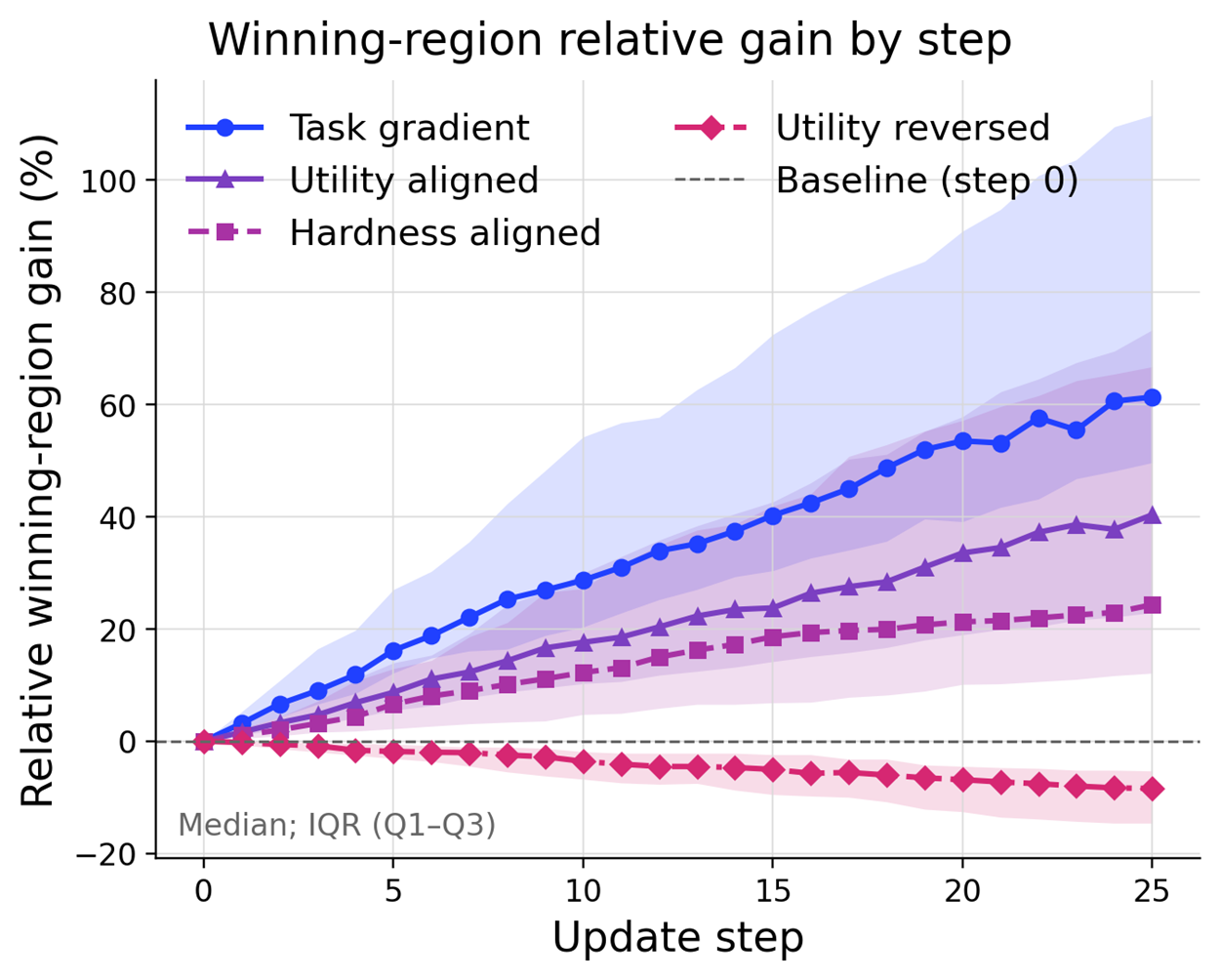}
    \captionof{figure}{
        Long-horizon winning-region evolution under different
        weight allocations.
    }
    \label{fig:e2_multistep_trajectory}
\end{minipage}
\par\medskip

\begin{figure}[!htbp]
    \centering
    \includegraphics[width=1.\linewidth]{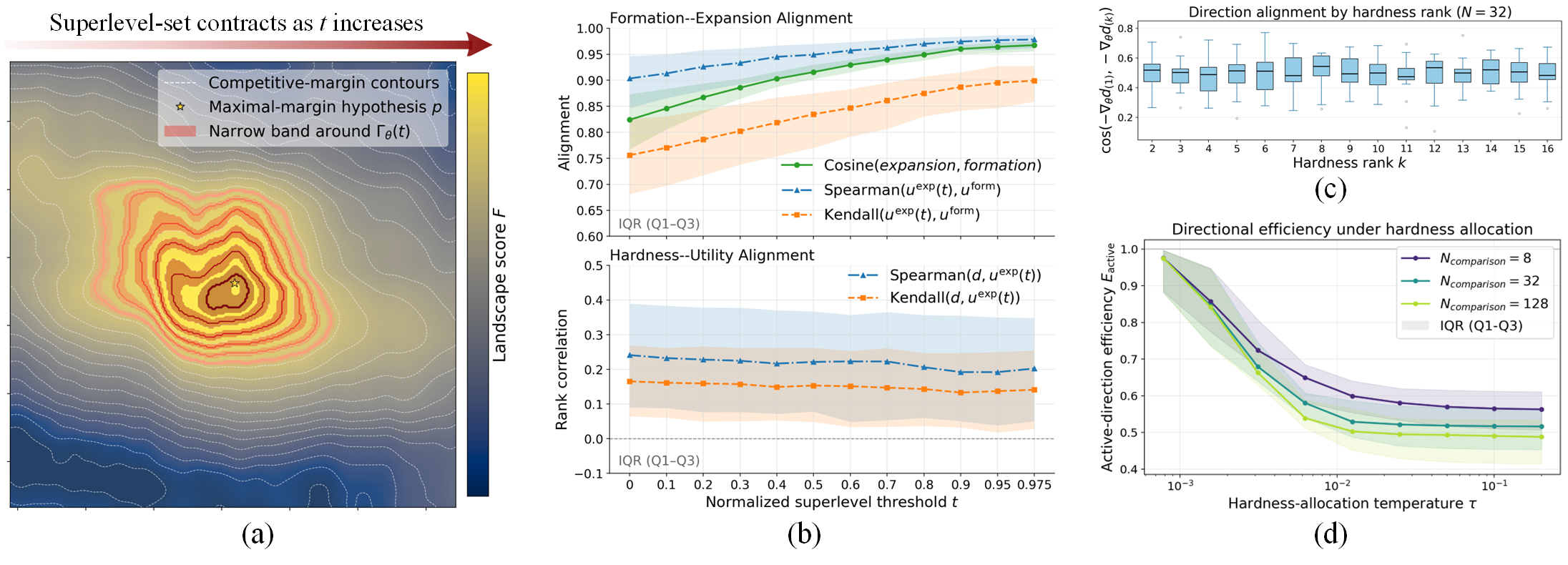}

    \caption[Formation--expansion continuity and the directional limitation of hardness.]{
        Formation--expansion continuity and the directional limitation of hardness.
        Superlevel contraction recovers the formation regime, while hardness
        remains insufficient to characterize comparison utility and its aggregation.
        {\footnotesize
        Shaded bands denote the IQR ($Q_1$--$Q_3$).
        In (c), $k$ denotes hardness rank, with $k=1$ the strongest comparison.
        In (d), $N$ denotes the comparison-set size.}
    }
    \label{fig:formation_expansion_hardness}
\end{figure}

\paragraph{Boundary contraction and the formation limit.}
Section~\ref{sec:formation_expansion} predicts that, as a winning
region approaches formation, its expansion direction becomes
height-dominated and aligns with
$\nabla_\theta m_\theta^\star$.
We probe this limiting geometry at fixed $\theta$ by evaluating the
boundary aggregation on normalized superlevel sets
$\Gamma_\theta(t)
=
\{y\in\operatorname{int}\mathcal G:
m_\theta(y)=t\,m_\theta^\star\}$.
Increasing $t$ contracts the boundary toward the maximal-margin
hypothesis $p$ (Fig.~\ref{fig:formation_expansion_hardness}(a)),
thereby progressively localizing the expansion response around the
competitive-height maximum.
Consistent with the height-dominance prediction, its alignment with
the formation direction $\nabla_\theta m_\theta^\star$ increases
under contraction (Fig.~\ref{fig:formation_expansion_hardness}(b),
top).
Equation~\eqref{eq:formation_comparison_direction} further identifies
the limiting formation direction with the strongest comparison,
$\nabla_\theta m_\theta^\star=-\nabla_\theta d_h$.
However, this task relevance does not extend through the hardness
ranking: hardness--utility rank agreement remains low even as expansion
approaches formation (Fig.~\ref{fig:formation_expansion_hardness}(b),
bottom).
Figure~\ref{fig:formation_expansion_hardness}(c) explains why:
top-hard comparisons remain directionally heterogeneous with respect
to $-\nabla_\theta d_h$.
Thus, proximity in scalar hardness does not imply proximity in the
task-relevant parameter direction.
This directional heterogeneity becomes relevant once a loss distributes
weight over multiple comparisons.
To quantify how much of the allocated directional mass remains aligned
with the formation reference
$v_h=-\nabla_\theta d_h$, we define the active-direction efficiency
$E_{\mathrm{active}}
:=
\left(\sum_i q_i\|v_i\|\right)^{-1}
\sum_i q_i
\frac{\langle v_h,v_i\rangle}{\|v_h\|},
v_i=-\nabla_\theta d_i.$
It is the $q_i\|v_i\|$-weighted average directional alignment with the
hardest comparison, and equals one for hardest-only allocation.
For InfoNCE, increasing the temperature $\tau$ broadens the allocation
beyond the strongest comparison.
Because these additional directions are heterogeneous with respect to
$v_h$, $E_{\mathrm{active}}$ decreases as the allocation broadens
(Fig.~\ref{fig:formation_expansion_hardness}(d)), indicating that
temperature controls allocation concentration relative to both the
available set size and its hardness distribution.

\paragraph{Realizing task tolerance under finite candidate budgets.}

\begin{figure}[!htbp]
    \centering
    \begin{minipage}[t]{0.5\linewidth}
        \vspace{0pt}
        \begingroup
        \centering
        \captionsetup{position=top,skip=6pt}
        \captionof{table}{
             Winning-region growth and finite-budget recall after
             10 continuation epochs, averaged over three random seeds.
        }
        \label{tab:continuation_training}
        \small
        \setlength{\tabcolsep}{2.5pt}
\begin{tabular}{@{}l@{\hspace{2.pt}}c@{\hspace{2.pt}}cc@{}}
    \toprule
    Metric (\%) & Baseline & Hardness & Task \\
    \midrule

    \multicolumn{4}{l}{Zurich} \\
    Mean $\Delta W$
    & ---
    & $+2.4$
    & $\mathbf{+5.1}$ \\
    R@1, higher $B$
    & $86.2$
    & $86.2$ {\scriptsize $(0.0\%)$}
    & $\mathbf{88.3}$ {\scriptsize $(+2.4\%)$} \\
    R@1, lower $B$
    & $64.4$
    & $64.4$ {\scriptsize $(0.0\%)$}
    & $\mathbf{67.8}$ {\scriptsize $(+5.2\%)$} \\

    \addlinespace[2pt]
    \multicolumn{4}{l}{Oxford} \\
    Mean $\Delta W$
    & ---
    & $-6.1$
    & $\mathbf{+6.6}$ \\
    R@1, higher $B$
    & $86.8$
    & $86.1$ {\scriptsize $(-0.9\%)$}
    & $\mathbf{89.4}$ {\scriptsize $(+3.0\%)$} \\
    R@1, lower $B$
    & $82.2$
    & $81.4$ {\scriptsize $(-0.9\%)$}
    & $\mathbf{85.7}$ {\scriptsize $(+4.3\%)$} \\

    \bottomrule
\end{tabular}
        \par
        \endgroup
        \smallskip
    {\footnotesize
    \textit{Note.} $\Delta W$ is the percentage change in mean
    winning-region measure from the initial checkpoint.
    Parentheses report relative R@1 changes from Baseline.
    Standard deviations are reported in
    Table~\ref{tab:app-continuation-multiseed}.\par}
    \end{minipage}
    \hfill
    \begin{minipage}[t]{0.48\linewidth}
        \vspace{0pt}
        \centering
        \captionsetup{position=top,skip=6pt}
        \captionof{figure}{
    Relative changes in winning-region measure and higher-budget
    R@1 across different random seeds (mean $\pm$ std).
        }
        \label{fig:continuation_training}
        \includegraphics[width=\linewidth]{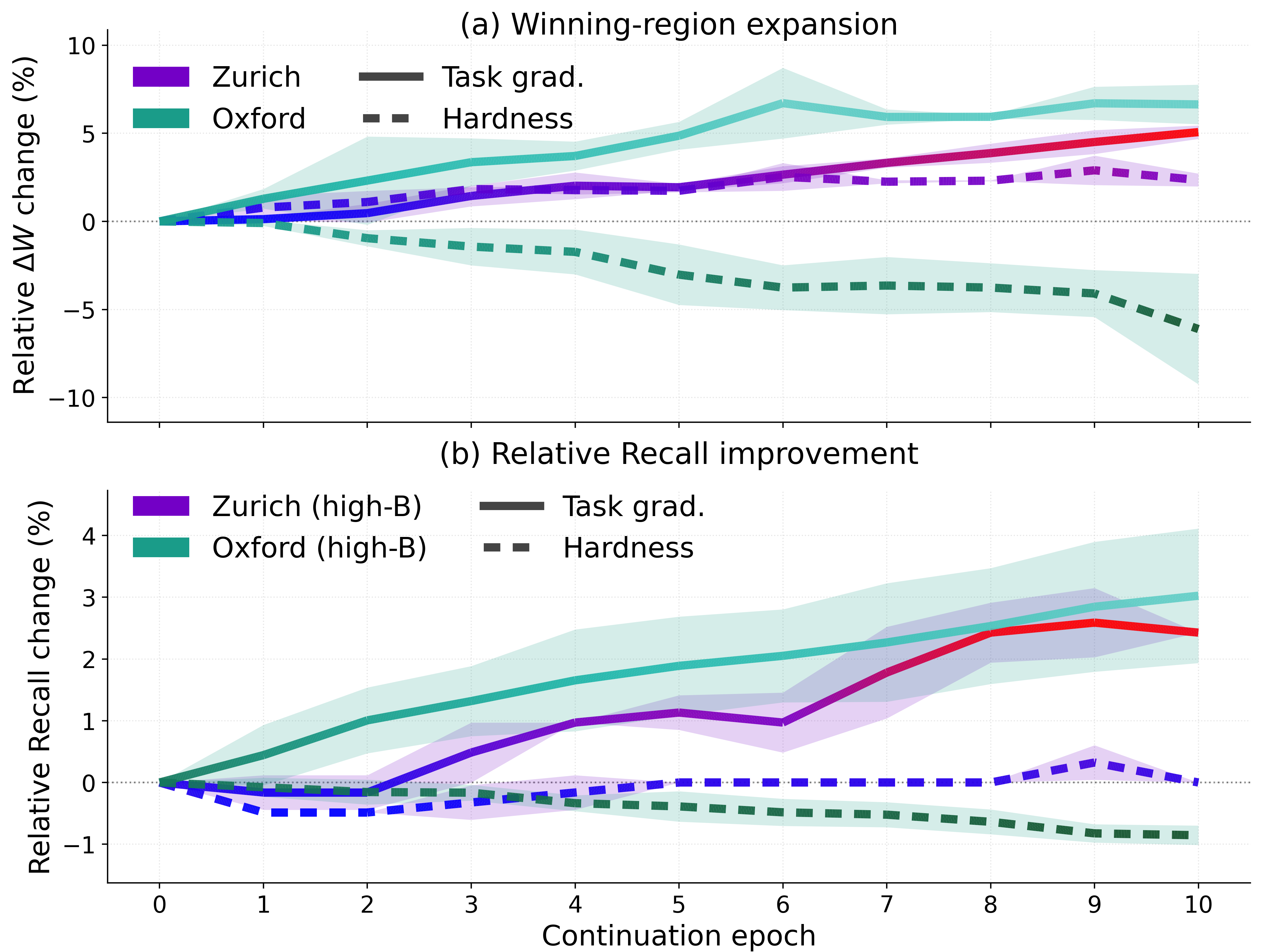}
    \end{minipage}
\end{figure}

Finally, we test whether task-directed winning-region expansion transfers
to task performance in actual training.
We use InfoNCE as a representative hardness-driven objective
that aggregates comparison gradients by hardness, and compare its gradient with our task-directed gradient for expanding the winning region defined by task tolerance.
Both branches resume from the same checkpoint, selected after multiple epochs of InfoNCE training when retrieval performance has largely saturated. Their update magnitudes are normalized to isolate the effect of optimization direction.
As shown in Table~\ref{tab:continuation_training} and
Fig.~\ref{fig:continuation_training}, the task-directed updates preserve a consistent directional correspondence between winning-region evolution and Recall@1, and  Winning-region expansion is accompanied by task improvements across both datasets and candidate budgets.
This is consistent with Section~\ref{sec:why_region_matters}, which shows that larger winning regions raise the lower bound on task-success probability.
Interestingly, the winning-region geometry also provides a complementary perspective on hardness-driven optimization. Despite the near-saturated Recall@1, continued InfoNCE training still induces noticeable geometric changes, including fluctuations and contraction of the winning region.

\section{Conclusion}
This work develops a geometric analysis of contrastive learning under task-defined
tolerance. We characterize task-valid behavior through the winning-region
measure and derive task-optimal reference directions for region expansion and
formation. The Coarea representation further places the two regimes on a common first-order footing, providing a task-side reference for evaluating
comparison-induced update directions.
Our experiments validate the main predictions of the analysis: task-utility
alignment consistently predicts the direction of winning-region change, and the resulting geometric responses agree with the theoretical characterization of region formation and expansion. They further confirm that the geometry of winning-region is meaningfully related to how well the learned score landscape realizes task-defined tolerance under practical inference approximation.
Overall, our analysis establishes a geometric connection between task-defined
tolerance and contrastive learning, linking task-level objectives to the
parameter-space directions through which contrastive losses shape the score
landscape.

\section*{AI use statement}
The drafting and linguistic refinement of portions of this paper, as well as
the formatting of \LaTeX{} and the references, were assisted by generative artificial intelligence tools. All content generated with the assistance of artificial intelligence has been reviewed and
revised by the authors. The authors have verified the mathematical proofs,
experimental data, cited references, and scientific conclusions by cross-referencing their
derivation processes, code, experimental results, and cited literature, and assume full
responsibility for the final content of this paper.

\bibliography{references}
\bibliographystyle{iclr2027_conference}

\appendix
\setcounter{secnumdepth}{2}

\section*{Supplementary Material}





\section{Notation and Regularity Conditions}
\label{app:regularity}

\subsection{Main Notation}
For completeness, Table~\ref{tab:main_notation} summarizes the principal
task-side and loss-side notation used throughout the paper.
Proof-local auxiliary quantities are defined separately at their first
occurrence.

\begin{table*}[!htbp]
    \centering
    \caption{Notation for the main task- and loss-side objects.}
    \label{tab:main_notation}
    \renewcommand{\arraystretch}{1.12}
    \begin{tabularx}{\textwidth}{l l X}
        \toprule
        Symbol & Term & Meaning / definition \\
        \midrule

        $\mathcal Y$
        & Hypothesis space
        & Space of all candidate hypotheses. \\

        $\mathcal G\subseteq\mathcal Y$
        & Acceptable set
        & Task-defined subset of the hypothesis space satisfying the prescribed
        task tolerances, independent of the current model state. \\

        $F_\theta(y)$
        & Score landscape
        & Score assigned by the current model to hypothesis $y$. \\

        $m_\theta(y)$
        & Competitive margin
        & Score advantage of $y\in\mathcal G$ over the strongest unacceptable alternative:
        $m_\theta(y)
        =
        F_\theta(y)
        -
        \sup_{z\in\mathcal Y\setminus\mathcal G}F_\theta(z)$. \\

        $\mathcal R_\theta$
        & Winning region
        & Subset of the acceptable set with positive competitive margin:
        $\mathcal R_\theta
        =
        \{y\in\mathcal G:m_\theta(y)>0\}$. \\

        $W_\theta$
        & Winning-region measure
        & Measure of the winning region under the reference measure $\mu$:
        $W_\theta=\mu(\mathcal R_\theta)$. \\

        $\Gamma_\theta$
        & Competitive boundary
        & Zero-margin boundary of the winning region:
        $\Gamma_\theta
        =
        \{y\in\operatorname{int}\mathcal G:m_\theta(y)=0\}$. \\

        $m_\theta^\star$
        & Maximum competitive margin
        & Maximum competitive margin within the acceptable set:
        $m_\theta^\star
        =
        \sup_{y\in\mathcal G}m_\theta(y)$. \\

        $\mathcal S_\theta$
        & Local shape factor
        & Local geometric factor that converts competitive height into
        winning-region extent near region birth, as in
        $W_\theta\approx\mathcal S_\theta m_\theta^\star$
        for a two-dimensional hypothesis landscape. \\


        $d_i$
        & Comparison deficit / hardness
        & Violation associated with comparison $i$; for example,
        $d_i=s_i^- - s^+$. \\

        $-\nabla_\theta d_i$
        & Comparison-induced direction
        & Parameter direction induced by reducing the deficit of comparison $i$. \\

        $u_i$
        & Task utility
        & First-order effect of the comparison-induced direction on the
        task-relevant landscape functional:
        $u_i
        =
        \langle
        \nabla_\theta J_\theta,
        -\nabla_\theta d_i
        \rangle$. \\

        $w_i$
        & Comparison gradient weight
        & Gradient weight assigned by the loss to comparison $i$:
        $w_i=\partial L/\partial d_i$. \\

        $\lambda$
        & Total gradient weight
        & Sum of comparison-gradient weights:
        $\lambda=\sum_i w_i$. \\

        $q_i$
        & Normalized gradient allocation
        & Normalized allocation of gradient weight:
        $q_i=w_i/\lambda$. \\

        \bottomrule
    \end{tabularx}
\end{table*}

\subsection{Regularity Conditions and Scope}
We state explicitly the local conditions under which the ordinary gradients in
the main text are well defined. In a neighborhood of the competitive boundary,
the hypothesis space is represented by a finite-dimensional Euclidean chart of
dimension $D$, the acceptable set $\mathcal G$ is fixed with respect to
$\theta$, and the reference measure has density $\rho$ with respect to the
local volume element. The density is continuous and nonnegative. The
competitive margin is continuously differentiable in $(\theta,y)$ in the
first-variation and coarea arguments below.

The supremum over unacceptable hypotheses is assumed to be attained by a
locally unique, stable branch $h_\theta$. Consequently,
\[
m_\theta(y)=F_\theta(y)-F_\theta(h_\theta)
\]
is ordinarily differentiable with respect to $\theta$ along the branch. If the
strongest unacceptable hypothesis is tied or switches under an infinitesimal
perturbation, the corresponding statements hold only directionally, with the
active-set version of Danskin's theorem; a single classical gradient need not
exist at such a switching point.

For expansion, the free competitive boundary
\[
\Gamma_\theta
=
\{y\in\operatorname{int}\mathcal G:m_\theta(y)=0\}
\]
is assumed compact and regular:
$\nabla_y m_\theta(y)\neq0$ on $\Gamma_\theta$. Any portion of
$\partial\mathcal G$ is task-fixed and therefore has zero normal velocity. The
formulas below concern the moving free boundary; possible corners where it meets
$\partial\mathcal G$ are excluded from the local argument (or, equivalently,
are assumed to have zero surface measure).

To keep the correspondence with the main text explicit, $p_\theta$ and
$h_\theta$ below are the same objects denoted there by $p$ and $h$; the
subscript only exposes their parameter dependence inside the proofs. Symbols
such as $A_\theta$, $e_\theta$, $\phi_i$, and $G_i$ are proof-local auxiliary
quantities and are defined at their first occurrence.

\section{First Variation of Winning-Region Measure}
\label{app:first-variation}

\begin{proposition}[Boundary displacement and mass variation]
\label{prop:first-variation}
Let $\delta\theta$ be a small parameter perturbation. At a fixed hypothesis
$y$, denote the induced first-order margin change by
\[\delta m_\theta(y):=\langle\nabla_\theta m_\theta(y),\delta\theta\rangle.\]
For $y\in\Gamma_\theta$, let $\delta r(y)$ be the signed first-order
displacement of the free boundary along $n_{\mathrm{out}}(y)$. Under the
conditions in Appendix~\ref{app:regularity},
\begin{align}
\delta r(y)
&=
\frac{\delta m_\theta(y)}{\|\nabla_y m_\theta(y)\|},
\label{eq:app-boundary-displacement}\\
\delta W_\theta
&:=
\int_{\Gamma_\theta}
\frac{\delta m_\theta(y)}{\|\nabla_y m_\theta(y)\|}
\rho(y)\,dS(y).
\label{eq:app-mass-variation}
\end{align}
Here $\delta W_\theta$ denotes the first-order part of
$W_{\theta+\delta\theta}-W_\theta$. In particular,
\begin{equation}
\nabla_\theta W_\theta
=
\int_{\Gamma_\theta}
\frac{\nabla_\theta m_\theta(y)}
{\|\nabla_y m_\theta(y)\|}
\rho(y)\,dS(y).
\label{eq:app-winning-gradient}
\end{equation}
\end{proposition}

\begin{proof}
The winning side of the level set is $m_\theta>0$, so its outward unit
normal is
\[
n_{\mathrm{out}}(y)
=
-\frac{\nabla_y m_\theta(y)}{\|\nabla_y m_\theta(y)\|}.
\]
Regularity of the zero level set permits a local normal parametrization of the
perturbed boundary. Thus a point $y\in\Gamma_\theta$ has a corresponding point
\[
y'
=
y+\delta r(y)n_{\mathrm{out}}(y)+o(\|\delta\theta\|)
\]
on the perturbed boundary, where the implicit-function theorem gives
$\delta r(y)=O(\|\delta\theta\|)$. The identity
$m_{\theta+\delta\theta}(y')=0$ and a joint first-order expansion give
\begin{align*}
0
&=
m_\theta(y)
+\delta m_\theta(y)
+\delta r(y)
\nabla_y m_\theta(y)^\top n_{\mathrm{out}}(y)
+o(\|\delta\theta\|)\\
&=
\delta m_\theta(y)
-\delta r(y)\|\nabla_y m_\theta(y)\|
+o(\|\delta\theta\|),
\end{align*}
because $m_\theta(y)=0$ and
$\nabla_y m_\theta(y)^\top n_{\mathrm{out}}(y)
=-\|\nabla_y m_\theta(y)\|$. Equating the first-order terms proves
Eq.~\eqref{eq:app-boundary-displacement}. Its sign is consistent with the
convention: a positive margin perturbation moves the zero set outward.

The Hadamard first-variation formula for a domain with fixed density gives
\[
\delta W_\theta
=
\int_{\Gamma_\theta}\rho(y)\delta r(y)\,dS(y).
\]
The task boundary $\partial\mathcal G$ contributes nothing because it is fixed.
Substitution of Eq.~\eqref{eq:app-boundary-displacement} proves
Eq.~\eqref{eq:app-mass-variation}. Finally, substituting
$\delta m_\theta(y)=\langle\nabla_\theta m_\theta(y),\delta\theta\rangle$
and moving the common $\delta\theta$ outside the integral yields
Eq.~\eqref{eq:app-winning-gradient}.
\end{proof}

Equivalently, including the higher-order remainder,
\[
W_{\theta+\delta\theta}-W_\theta
=
\left\langle\nabla_\theta W_\theta,\delta\theta\right\rangle
+o(\|\delta\theta\|),
\]
which is the precise differential interpretation of
Eqs.~\eqref{eq:boundary_displacement}--\eqref{eq:winning_region_gradient}.

\begin{corollary}[Comparison and loss responses]
\label{cor:utility-response}
For the comparison-induced step
$\delta\theta_i=-\eta\nabla_\theta d_i$,
\[
W_{\theta+\delta\theta_i}-W_\theta
=
\eta u_i^{\mathrm{exp}}+o(\eta),
\qquad
u_i^{\mathrm{exp}}
=
\left\langle
\nabla_\theta W_\theta,-\nabla_\theta d_i
\right\rangle.
\]
If $L=L(d_1,\ldots,d_N)$ is differentiable and
$w_i=\partial L/\partial d_i$, then the gradient step
$\delta\theta=-\eta\nabla_\theta L$ satisfies
\[
W_{\theta+\delta\theta}-W_\theta
=
\eta\sum_{i=1}^N w_i u_i^{\mathrm{exp}}+o(\eta).
\]
\end{corollary}

\begin{proof}
The first identity follows by substituting
$\delta\theta_i=-\eta\nabla_\theta d_i$ into the
first-order expansion above. The chain rule gives
$-\nabla_\theta L=\sum_iw_i(-\nabla_\theta d_i)$;
linearity of the differential then proves the second identity.
\end{proof}

\section{Formation Direction Before Region Birth}
\label{app:formation}

\begin{proposition}[Envelope identity and the critical comparison]
\label{prop:formation-envelope}
Suppose the maximum
\[
m_\theta^\star=\sup_{y\in\mathcal G}m_\theta(y)
\]
is attained, throughout a parameter neighborhood, by a unique active maximizer
$p_\theta\in\operatorname{int}\mathcal G$. Assume that $p_\theta$ is a
$C^1$ parameter branch and that $m_\theta$ is continuously differentiable near
$(\theta,p_\theta)$. (For example, the branch condition follows locally from
the implicit-function theorem when the interior maximizer is nondegenerate and
remains the unique global maximizer.) Then
\begin{equation}
\nabla_\theta m_\theta^\star
=
\nabla_\theta m_\theta(p_\theta).
\label{eq:app-envelope}
\end{equation}
If $h_\theta$ is the locally unique, stable strongest unacceptable hypothesis
whose optimal-value branch is differentiable as in
Appendix~\ref{app:regularity},
and
\[
d_h
:=
F_\theta(h_\theta)-F_\theta(p_\theta),
\]
then
\begin{equation}
-\nabla_\theta d_h
=
\nabla_\theta m_\theta^\star.
\label{eq:app-critical-comparison}
\end{equation}
\end{proposition}

\begin{proof}
The interior first-order condition is
$\nabla_y m_\theta(p_\theta)=0$. Differentiating
$m_\theta^\star=m_\theta(p_\theta)$ gives
\[
\nabla_\theta m_\theta^\star
=
\partial_\theta m_\theta(p_\theta)
+
\left(D_\theta p_\theta\right)^\top
\nabla_y m_\theta(p_\theta)
=
\partial_\theta m_\theta(p_\theta),
\]
which proves Eq.~\eqref{eq:app-envelope}. This is the local envelope identity.
Moreover, stability of the two active branches gives the exact scalar identity
\[
d_h
=F_\theta(h_\theta)-F_\theta(p_\theta)
=-m_\theta(p_\theta)
=-m_\theta^\star
\]
throughout the local branch. Differentiating it proves
Eq.~\eqref{eq:app-critical-comparison}.
\end{proof}

When $m_\theta^\star<0$, the strict superlevel set defining
$\mathcal R_\theta$ is empty; whenever this strict negative gap persists under
small parameter perturbations, $W_\theta$ is locally constant at zero. At the
threshold $m_\theta^\star=0$, the strict superlevel set is still empty, but a
favorable infinitesimal perturbation may create a positive-mass component, so
an ordinary gradient of $W_\theta$ need not exist there. The formation quantity
$m_\theta^\star$ therefore supplies the relevant smooth first-order signal on
the pre-birth branch and up to the zero crossing. Increasing it moves the best
acceptable hypothesis toward region birth. Equation~\eqref{eq:app-critical-comparison} also
clarifies that the relevant comparison is the task-side pair
$(p_\theta,h_\theta)$; it need not coincide with the hardest member of a
particular sampled training batch.

\section{Formation--Expansion Connection Near Region Birth}
\label{app:formation-expansion}

We now consider the one-sided regime $m_\theta^\star\to0^+$. In addition to
the conditions above, assume that $m_\theta$ is $C^3$ in $y$ near
$p_\theta$, that
\[
H_\theta:=-\nabla_y^2m_\theta(p_\theta)\succ0,
\]
and that these bounds are uniform along the local parameter branch. More
precisely, assume that there are constants $r_0,\kappa>0$, independent of
$\theta$ sufficiently near birth, such that the ball $B(p_\theta,r_0)$ lies
inside the common Taylor neighborhood and
\[
\sup_{y\in\mathcal G\setminus B(p_\theta,r_0)}m_\theta(y)
\leq-\kappa.
\]
Thus the winning region and its zero-level boundary near birth are exactly the
isolated component born at $p_\theta$; no remote zero-level component
contributes to $W_\theta$. Finally, assume $\rho(p_\theta)>0$ and that
$y \mapsto \nabla_\theta m_\theta(y)$ is locally uniformly continuous in $y$,
uniformly with respect to $\theta$ along the local parameter branch near birth.

\begin{lemma}[Collapse of the emerging boundary]
\label{lem:boundary-collapse}
Under these assumptions,
\begin{equation}
\sup_{y\in\Gamma_\theta}\|y-p_\theta\|
=
O\!\left(\sqrt{m_\theta^\star}\right)
\longrightarrow0.
\label{eq:app-boundary-collapse}
\end{equation}
\end{lemma}

\begin{proof}
Writing $y=p_\theta+\Delta y$, Taylor's theorem gives
\[
m_\theta(p_\theta+\Delta y)
=
m_\theta^\star
-\frac12\Delta y^\top H_\theta\Delta y
+R_\theta(\Delta y),
\qquad
|R_\theta(\Delta y)|\leq C\|\Delta y\|^3.
\]
Uniform positive definiteness supplies a constant $\lambda_0>0$ with
$\lambda_{\min}(H_\theta)\geq\lambda_0$. In a sufficiently small uniform
neighborhood, the remainder is bounded by
$\lambda_0\|\Delta y\|^2/4$, and hence
\[
m_\theta(p_\theta+\Delta y)
\leq
m_\theta^\star-\frac{\lambda_0}{4}\|\Delta y\|^2.
\]
The uniform gap outside $B(p_\theta,r_0)$ ensures that, for sufficiently small
$m_\theta^\star>0$, the entire zero-level boundary lies in this neighborhood.
Setting $m_\theta(y)=0$ therefore yields
$\|y-p_\theta\|^2\leq4m_\theta^\star/\lambda_0$, proving the claim.
\end{proof}

\begin{proposition}[Directional connection at emergence]
\label{prop:directional-connection}
For $m_\theta^\star>0$, define
\[
A_\theta
:=
\int_{\Gamma_\theta}
\frac{\rho(y)}{\|\nabla_y m_\theta(y)\|}\,dS(y)>0.
\]
Then
\begin{equation}
\nabla_\theta W_\theta
=
A_\theta\bigl(\nabla_\theta m_\theta^\star+e_\theta\bigr),
\qquad
\|e_\theta\|
\leq
\sup_{y\in\Gamma_\theta}
\|\nabla_\theta m_\theta(y)-\nabla_\theta m_\theta(p_\theta)\|
\longrightarrow0.
\label{eq:app-direction-decomposition}
\end{equation}
If, in addition,
\begin{equation}
\frac{\|e_\theta\|}{\|\nabla_\theta m_\theta^\star\|}
\longrightarrow0,
\label{eq:app-relative-error}
\end{equation}
then
\begin{equation}
\frac{\nabla_\theta W_\theta}{\|\nabla_\theta W_\theta\|}
\longrightarrow
\frac{\nabla_\theta m_\theta^\star}
{\|\nabla_\theta m_\theta^\star\|},
\qquad m_\theta^\star\to0^+.
\label{eq:app-direction-limit}
\end{equation}
A sufficient condition for Eq.~\eqref{eq:app-relative-error} is
$\|\nabla_\theta m_\theta^\star\|\geq c>0$ along the branch.
\end{proposition}

\begin{proof}

By Proposition~\ref{prop:first-variation},
\[
\nabla_\theta W_\theta
=
\int_{\Gamma_\theta}
a_\theta(y)\nabla_\theta m_\theta(y)\,dS(y),
\qquad
a_\theta(y):=
\frac{\rho(y)}{\|\nabla_y m_\theta(y)\|}>0.
\]
Using Eq.~\eqref{eq:app-envelope}, add and subtract
$\nabla_\theta m_\theta(p_\theta)=\nabla_\theta m_\theta^\star$ inside the
integral. This gives Eq.~\eqref{eq:app-direction-decomposition} with
\[
e_\theta
=
\frac{1}{A_\theta}
\int_{\Gamma_\theta}a_\theta(y)
\bigl[\nabla_\theta m_\theta(y)
-\nabla_\theta m_\theta(p_\theta)\bigr]\,dS(y).
\]
Because $a_\theta$ is positive, the norm of this weighted average is bounded
by the displayed supremum. Lemma~\ref{lem:boundary-collapse} and local uniform
continuity make that supremum vanish. Under
Eq.~\eqref{eq:app-relative-error}, normalization is continuous at the
nonzero vector $\nabla_\theta m_\theta^\star$, while the positive scalar
$A_\theta$ has no effect on direction. Equation~\eqref{eq:app-direction-limit}
follows.
\end{proof}

Combining Eqs.~\eqref{eq:app-critical-comparison} and
\eqref{eq:app-direction-limit} yields
\[
\cos\!\left(\nabla_\theta W_\theta,-\nabla_\theta d_h\right)
\longrightarrow1.
\]
The result is independent of the local dimension $D$: dimension changes the
positive prefactor $A_\theta$, and hence gradient magnitude, but not the
limiting normalized direction.

\paragraph{Local height--shape relation.}
The direction theorem above does not differentiate an uncontrolled asymptotic
remainder. A separate quadratic surrogate supplies the geometric
interpretation used in the main text. Freeze the density at
$\rho(p_\theta)$ and set
\[
m_\theta^{\mathrm{quad}}(p_\theta+\Delta y)
=
m_\theta^\star-\frac12\Delta y^\top H_\theta\Delta y.
\]
Its positive region is the ellipsoid
$\Delta y^\top H_\theta\Delta y<2m_\theta^\star$. Under
$z=H_\theta^{1/2}\Delta y$ and with
$V_D=\pi^{D/2}/\Gamma(D/2+1)$, its mass is exactly
\begin{equation}
W_\theta^{\mathrm{quad}}
=
\mathcal S_\theta^{(D)}(m_\theta^\star)^{D/2},
\qquad
\mathcal S_\theta^{(D)}
:=
2^{D/2}V_D
\frac{\rho(p_\theta)}{\sqrt{\det H_\theta}}.
\label{eq:app-D-mass-scaling}
\end{equation}
For completeness, the same coefficient gives the leading-order mass of the
smooth landscape. Indeed, under the rescaling
\[
\Delta y
=
\sqrt{2m_\theta^\star}\,H_\theta^{-1/2}z,
\]
the uniform third-order Taylor remainder is
$O((m_\theta^\star)^{3/2}\|z\|^3)$, so the rescaled positive-margin domain
converges to the unit ball $\{z:\|z\|<1\}$. Continuity of $\rho$ gives
$\rho(p_\theta+\Delta y)=\rho(p_\theta)+o(1)$ uniformly on the shrinking
component. The change of variables and dominated convergence therefore yield
\begin{equation}
W_\theta
=
\mathcal S_\theta^{(D)}(m_\theta^\star)^{D/2}
+o\!\left((m_\theta^\star)^{D/2}\right).
\label{eq:app-smooth-mass-scaling}
\end{equation}
We do not differentiate Eq.~\eqref{eq:app-smooth-mass-scaling}, because a
little-$o$ remainder need not have a correspondingly controlled parameter
derivative. For the following exact quadratic-surrogate differentiation, assume
in addition that the maps
$\theta\mapsto p_\theta$, $\theta\mapsto H_\theta$, and
$\theta\mapsto\rho(p_\theta)$ are $C^1$ along the branch. These conditions hold,
for example, when the maximizer branch is $C^1$, $\rho$ is $C^1$ near that
branch, and the mixed derivatives needed to differentiate
$H_\theta=-\nabla_y^2m_\theta(p_\theta)$ are continuous. Consequently
$\mathcal S_\theta^{(D)}$ is $C^1$. Within the exact quadratic surrogate,
differentiation is then legitimate and gives
\begin{equation}
\nabla_\theta W_\theta^{\mathrm{quad}}
=
\frac D2\mathcal S_\theta^{(D)}
(m_\theta^\star)^{D/2-1}\nabla_\theta m_\theta^\star
+
(m_\theta^\star)^{D/2}\nabla_\theta\mathcal S_\theta^{(D)}.
\label{eq:height_shape_gradient_D}
\end{equation}
For $D=2$, $V_2=\pi$ and
\begin{equation}
W_\theta^{\mathrm{quad}}
=
\mathcal S_\theta m_\theta^\star,
\qquad
\nabla_\theta W_\theta^{\mathrm{quad}}
=
\mathcal S_\theta\nabla_\theta m_\theta^\star
+m_\theta^\star\nabla_\theta\mathcal S_\theta,
\qquad
\mathcal S_\theta
=
\frac{2\pi\rho(p_\theta)}{\sqrt{\det H_\theta}}.
\label{eq:height_shape_gradient2}
\end{equation}
Thus the second, shape-dependent channel is lower order near birth whenever
$\|\nabla_\theta\mathcal S_\theta\|/
(\mathcal S_\theta\|\nabla_\theta m_\theta^\star\|)$ remains bounded. This
surrogate decomposition explains the transition from height-dominated to
shape-aware growth; Proposition~\ref{prop:directional-connection}, rather than
formal differentiation of a little-$o$ term, supplies the rigorous directional
claim.

For any fixed comparison direction $-\nabla_\theta d_i$,
Eq.~\eqref{eq:app-direction-decomposition} also gives the precise utility
connection
\[
u_i^{\mathrm{exp}}
=
A_\theta
\left(
u_i^{\mathrm{form}}
+\left\langle e_\theta,-\nabla_\theta d_i\right\rangle
\right).
\]
Hence formation and expansion use the same task direction in the birth limit,
up to a positive geometric scale. For the frozen-density quadratic surrogate
in two dimensions, this scale can be identified exactly. Define
\[
A_\theta^{\mathrm{quad}}
:=
\int_{\{m_\theta^{\mathrm{quad}}=0\}}
\frac{\rho(p_\theta)}
{\|\nabla_y m_\theta^{\mathrm{quad}}(y)\|}
\,dS(y).
\]
Applying the coarea derivative to the exact identity
$W_\theta^{\mathrm{quad}}=\mathcal S_\theta m_\theta^\star$ while holding
$H_\theta$ and $\rho(p_\theta)$ fixed gives
\[
A_\theta^{\mathrm{quad}}
=
\frac{\partial W_\theta^{\mathrm{quad}}}
{\partial m_\theta^\star}
=
\mathcal S_\theta
=
\frac{2\pi\rho(p_\theta)}{\sqrt{\det H_\theta}}.
\]
Thus $\mathcal S_\theta$ is exactly, rather than only heuristically, the
two-dimensional quadratic-surrogate version of the geometric scale
$A_\theta$.

\section{Coarea Representation and the Discrete Narrow-Band Estimator}
\label{app:coarea}

Fix $\theta$ and define the proof-local scalar integrand
\[
\phi_i(y)
:=
\rho(y)
\left\langle
\nabla_\theta m_\theta(y),-\nabla_\theta d_i
\right\rangle.
\]
All integrals in this section are restricted to
$\operatorname{int}\mathcal G$. Assume that, for some $b_0>0$, the portion
$\{y\in\operatorname{int}\mathcal G:|m_\theta(y)|\leq b_0\}$ is compact,
$m_\theta$ is $C^1$ and has no critical point there, $\phi_i$ is continuous (hence integrable) on the compact narrow-band neighborhood,
and the level-set functional below is continuous at zero. These conditions
hold, for example, in a sufficiently small compact tubular neighborhood of a
regular zero level set when the displayed data are continuous.

\begin{proposition}[Coarea narrow-band limit]
\label{prop:coarea}
Under the preceding assumptions,
\begin{equation}
u_i^{\mathrm{exp}}
=
\lim_{b\to0^+}\frac{1}{2b}
\int_{\substack{y\in\operatorname{int}\mathcal G:\\|m_\theta(y)|<b}}
\rho(y)
\left\langle\nabla_\theta m_\theta(y),
-\nabla_\theta d_i\right\rangle dy.
\label{eq:app-coarea-limit}
\end{equation}
\end{proposition}

\begin{proof}
The coarea formula applied to $m_\theta$ gives, for $0<b<b_0$,
\begin{align}
\int_{\substack{y\in\operatorname{int}\mathcal G:\\|m_\theta(y)|<b}}
\phi_i(y)\,dy
&=
\int_{-b}^{b}G_i(t)\,dt,
\label{eq:app-coarea-slicing}\\
G_i(t)
&:=
\int_{m_\theta^{-1}(t)\cap\operatorname{int}\mathcal G}
\frac{\phi_i(y)}{\|\nabla_y m_\theta(y)\|}\,dS(y).
\label{eq:app-level-functional}
\end{align}
The factor $\|\nabla_y m_\theta\|^{-1}$ is the Jacobian converting level-set
spacing in margin coordinates to spatial thickness. Consequently it is not
discarded in the volume representation; it is encoded by the thickness of the
narrow band. Dividing Eq.~\eqref{eq:app-coarea-slicing} by $2b$ yields the
symmetric local average of $G_i$. Continuity at zero implies
\[
\lim_{b\to0^+}\frac1{2b}\int_{-b}^{b}G_i(t)\,dt
=G_i(0).
\]
Because $m_\theta^{-1}(0)\cap\operatorname{int}\mathcal G=\Gamma_\theta$ and
$G_i(0)$ is exactly the boundary expression in
Eq.~\eqref{eq:expansion_utility}, the result follows.
\end{proof}

For a uniform grid with cell volume $\Delta V$, the Riemann approximation at a
fixed bandwidth $b$ is
\begin{equation}
\widehat u_i^{\mathrm{exp}}
=
\frac{\Delta V}{2b}
\sum_{\substack{y_k\in\operatorname{int}\mathcal G:\\|m_\theta(y_k)|<b}}
\rho(y_k)
\left\langle\nabla_\theta m_\theta(y_k),
-\nabla_\theta d_i\right\rangle.
\label{eq:app-discrete-estimator}
\end{equation}
For every fixed $b>0$ whose band boundary has zero volume, this sum converges
to the band integral as the mesh is refined. The theoretical boundary utility
is then recovered by subsequently taking $b\to0^+$. At finite bandwidth and
finite resolution, Eq.~\eqref{eq:app-discrete-estimator} is therefore an
estimator, not an exact identity; its dependence on $b$ and $\Delta V$ is left
implicit, as in Eq.~\eqref{eq:coarea_discrete_estimator}. Nonuniform
discretizations require replacing $\Delta V$ by the individual cell volumes.

\section{Additional Empirical Analyses}
\label{app:additional_empirical_analyses}
Appendix ~\ref{app:additional_empirical_analyses} provides additional empirical analyses from three complementary perspectives. After summarizing the experimental settings, we first examine the numerical validity of the geometric analysis and its discrete approximation. We then investigate how different update policies deform the competitive landscape and how these geometric effects evolve under finite parameter updates. Finally, we examine how changes in winning-region geometry translate into task-level performance and compare geometry-guided optimization with tolerance-aware supervision.

\subsection{Experimental Settings and Data Sources}
\label{app:experimental_settings}
We evaluate our approach on two localization tasks: visual place recognition (VPR) and UAV geo-localization, representing one- and two-dimensional spatial hypothesis domains, respectively.

\paragraph{Dataset Sources}
For VPR, we use the publicly available Oxford RobotCar dataset~\citep{Maddern20171Y1}. For UAV geo-localization, we use Zurich orthophotography from the Swiss Federal Office of Topography (swisstopo) and UAV imagery of the same area provided by Wingtra. We will make this UAV dataset publicly available regardless of the acceptance of this paper.

\paragraph{Dataset Splitting}
For both datasets, we partition the sequentially ordered query data into contiguous training and test segments to avoid viewpoint overlap and evaluate generalization to unseen areas. Zurich is split at a 9:1 ratio, yielding 2,148 training and 239 test images. For Oxford RobotCar, we first apply a 7:3 split and then remove an intermediate transition segment of approximately 681\,m, resulting in 6,073 training and 3,785 test queries.

\paragraph{Evaluation Protocol}
We evaluate localization performance using Recall@1 while varying the spatial sampling intervals of candidate galleries. The corresponding task-specific recall thresholds (10\,m for VPR and 62.37\,m for UAV geo-localization) and candidate spacings for the two budgets are summarized in Table~\ref{tab:candidate_budget_settings}. Finer sampling produces denser galleries and reduces the upper bound on the distance to the nearest candidate, as discussed in Section~\ref{sec:why_region_matters}.
The winning-region measure is reported as a complementary geometric metric alongside task-level localization recall.

\paragraph{Network Architecture}
Both localization pipelines adopt a backbone–aggregator architecture: ResNet~\citep{he2016deep} with GeM pooling~\citep{radenovic2019finetuning} for VPR, and DINOv2~\citep{oquab2024dinov2} with SALAD aggregation for UAV geo-localization. During training, we update only ResNet layer4 and the GeM pooling parameter for VPR, and the SALAD module for UAV, keeping all preceding ResNet layers and the entire DINOv2 backbone (with adapters disabled) frozen.

These network architectures instantiate the parameterized scoring function introduced in the Introduction. Given a query image and a candidate reference associated with hypothesis \(y\), the fixed feature-extraction stages first produce intermediate representations, which are then mapped to global descriptors by the trainable components. The similarity between the resulting query and candidate descriptors defines the score \(F_\theta(x,y)\), where \(\theta\) denotes the parameters of the trainable mappings. Since the fixed feature-extraction stages are independent of \(\theta\), they can be absorbed into the input representation. Accordingly, \(x\) in our theoretical formulation corresponds to the query's intermediate feature representation rather than necessarily a raw image.

\subsection{Geometric Responses of the Competitive Boundary to Update Policies}
\label{app:boundary-deformation-visualization}

Equation~\eqref{eq:winning_region_measure_variation}
shows that the first-order effect of a parameter update on
the winning-region measure is governed by its induced margin
variation along the competitive boundary. Consequently,
updates that modify sampled comparison scores may have
different task-level effects depending on how they deform
the boundary. 

\begin{figure}[!htbp]
    \centering
    \includegraphics[width=\textwidth]{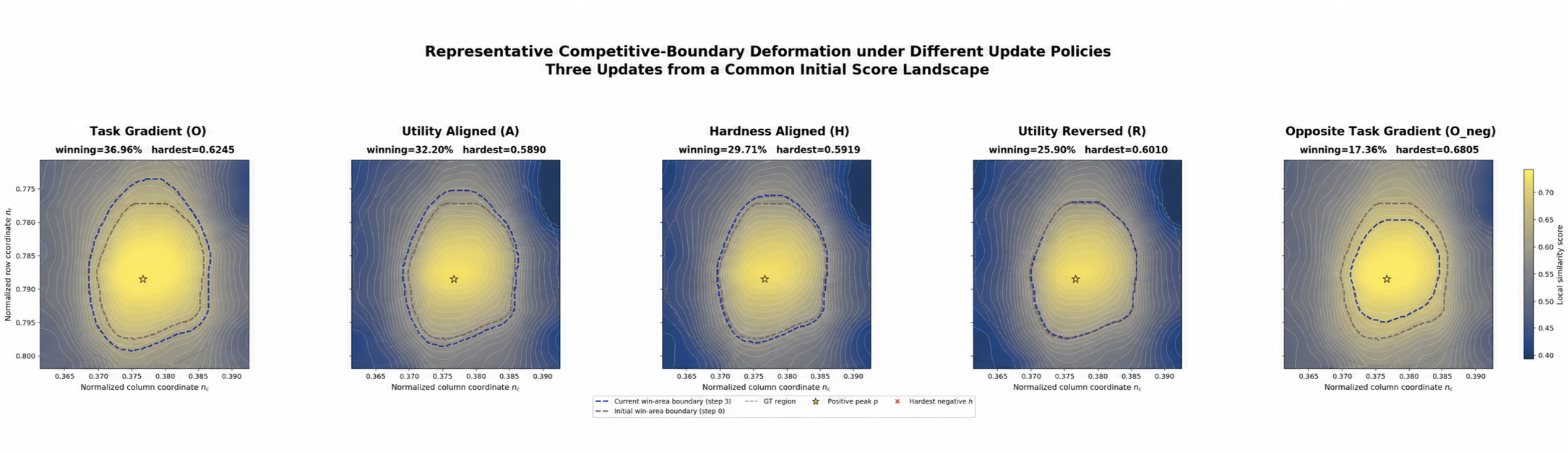}
\caption{
    Representative competitive-boundary deformation under different update policies.
    All panels share the same initial score landscape and show the result after three updates.
    Gray and blue dashed contours denote the initial and updated competitive boundaries,
    respectively; GT region denotes the acceptable set $\mathcal G$.
    The yellow star and red cross mark the maximal-margin acceptable hypothesis $p$
    and the strongest unacceptable hypothesis $h$, respectively.
    ``Winning'' denotes the local fraction of grid cells in the winning region,
    rather than the general measure $W_\theta$; ``hardest'' denotes
    $F_\theta(h)$, rather than the comparison deficit $d_h$.
}
    \label{fig:app-policy-boundary-deformation}
\end{figure}

Figure~\ref{fig:app-policy-boundary-deformation}
illustrates this geometric mechanism by comparing the
boundary responses to different update policies from a
common initial score landscape.
Starting from a common initial score landscape, we compare the five update policies defined in the main text:
the task-gradient direction (O), utility-aligned allocation
(A), hardness-aligned allocation (H), reversed-utility
allocation (R), and the opposite task-gradient direction
($O_{\mathrm{neg}}$). These policies correspond to direct
updates along the task gradient, comparison-weight allocation
based on different comparison attributes, and updates in the
opposite task-gradient direction, respectively. For A, H,
and R, we use the same comparison-weight spectrum and vary
only its assignment across comparisons, thereby examining
the effects of different allocation criteria on the
optimization outcomes. We perform three update steps for
each policy and observe the resulting competitive-boundary
deformations.

The visualization in Figure~\ref{fig:app-policy-boundary-deformation}
reveals distinct geometric responses across update policies, with the
local winning fractions following the ordering
$\mathrm{O} > \mathrm{A} > \mathrm{H} > \mathrm{R} > \mathrm{O}_{\mathrm{neg}}$.
Specifically, O, A, and H produce varying degrees of
winning-region expansion, whereas R and
$O_{\mathrm{neg}}$ lead to contraction. Notably, under
the same comparison-weight spectrum, A achieves a higher
local winning fraction than H, illustrating the different
task-level effects induced by different weight allocation
criteria. This observation is consistent with the theoretical
analysis of boundary-derived task utility in the main text.

\subsection{Numerical Alignment of Formation and Expansion Directions}
\label{app:formation-expansion-numerics}
Near winning-region formation, the analysis in
Section~\ref{sec:formation_expansion} identifies
competitive-height variation as the dominant contribution
to regional expansion. This suggests that, as the superlevel boundary
contracts toward the maximal-margin hypothesis,
the corresponding boundary-aggregated direction
should become increasingly aligned with the formation
direction
$g_\theta^{\mathrm{form}}=\nabla_\theta m_\theta^\star$.
We examine this geometric relationship by evaluating the
numerically aggregated direction
$\widehat g_\theta^{\mathrm{exp}}(t)$ on the normalized
superlevel boundary $\Gamma_\theta(t)$, which contracts
toward the maximal-margin hypothesis as $t$ increases.
The contraction is performed at fixed $\theta$, changing
the boundary used for aggregation rather than the
original winning-region measure $W_\theta$.

As shown in Table~\ref{tab:app-formation-expansion-alignment},
the directional cosine between expansion and formation
increases from 0.821 to 0.964, and their comparison-utility
rank agreement rises from 0.740 to 0.888. These trends,
also illustrated in
Figure~\ref{fig:formation_expansion_hardness},
show that the increasing alignment of the task directions
is accompanied by greater consistency in how they evaluate
individual comparison directions.
In contrast, the hardness--expansion rank agreement remains
low, decreasing from 0.161 to 0.134. This distinction
reflects an important property of the formation-limit
geometry: although the formation direction coincides
with the descent direction of the extremal comparison,
the task utility of other comparisons depends on their
parameter-space directions rather than their scalar
hardness alone. The results therefore support the
formation--expansion directional relationship while
reinforcing the distinction between comparison hardness
and task utility.

\begin{table}[!htbp]
    \centering
    \caption{
        Formation--expansion alignment under superlevel contraction.
        Values are means across valid queries with fixed model parameters.
        Form.--Exp. denotes Kendall's $\tau_b$ between
        formation- and expansion-utility rankings,
        while Hard.--Exp. denotes that between
        comparison hardness and expansion utility.
    }
    \label{tab:app-formation-expansion-alignment}
    \small
    \setlength{\tabcolsep}{4.5pt}
    \begin{tabular}{@{}cccc@{}}
        \toprule
        $t$
        & $\cos\!\left(\widehat g_\theta^{\mathrm{exp}}(t),
                 g_\theta^{\mathrm{form}}\right)$
        & Form.--Exp.
        & Hard.--Exp. \\
        \midrule
        0.000 & 0.821 & 0.740 & 0.161 \\
        0.500 & 0.915 & 0.816 & 0.147 \\
        0.975 & 0.964 & 0.888 & 0.134 \\
        \bottomrule
    \end{tabular}
\end{table}

\subsection{Bandwidth Sensitivity of the Discrete Expansion Direction}
\label{app:bandwidth-discretization}

In Section~\ref{sec:coarea_utility}, we have established the
finite-bandwidth estimator $\widehat g_\theta^{\mathrm{exp}}$
as a practical approximation to the continuous expansion
direction $g_\theta^{\mathrm{exp}}$.
We now examine its approximation quality under finite gallery
resolution and its sensitivity to the bandwidth $b$.

Direct evaluation of the continuous boundary integral requires
explicit access to the zero-level set and the spatial derivative
of the margin, which are generally unavailable for a discrete
retrieval gallery. The ordered one-dimensional structure of the
Oxford route, however, provides a convenient setting for
constructing an interpolated reference direction independently
of the finite-bandwidth estimator.

For each query, let $y(s)$ denote the reference hypothesis at
route coordinate $s$, and sort the acceptable gallery samples
by their route coordinates $s_i$. Denote their margins and
parameter gradients by $m_i:=m_\theta(y(s_i))$ and
$\nabla_\theta m_i:=\nabla_\theta m_\theta(y(s_i))$,
respectively. We identify consecutive samples with opposite-sign
margins, indexed by
$\mathcal I:=\{i:m_i m_{i+1}<0\}$.
For each such pair, let $\Delta s_i:=s_{i+1}-s_i$.
Assuming a piecewise-linear margin between adjacent samples,
the zero crossing is estimated as
$s_i^\star=s_i+\lambda_i\Delta s_i$, where
$\lambda_i=-m_i/(m_{i+1}-m_i)$.
We then linearly interpolate the parameter gradient at the
crossing and approximate the spatial margin derivative by
the local secant, giving
\[
\nabla_\theta m_\theta(y(s_i^\star))
\approx
(1-\lambda_i)\nabla_\theta m_i+
\lambda_i\nabla_\theta m_{i+1}
\]
and
\[
|\partial_s m_\theta(y(s_i^\star))|
\approx
\frac{|m_{i+1}-m_i|}{\Delta s_i}.
\]
Substituting these approximations into the one-dimensional
boundary-integral representation of
Eq.~\eqref{eq:winning_region_gradient} yields the interpolated
reference direction:
\begin{equation}
g_{\theta,\mathrm{ref}}^{\mathrm{exp}}
=
\sum_{i\in\mathcal I}
\rho(y(s_i^\star))
\frac{\Delta s_i}{|m_{i+1}-m_i|}
\left[
(1-\lambda_i)\nabla_\theta m_i
+
\lambda_i\nabla_\theta m_{i+1}
\right].
\label{eq:app-interpolated-reference-direction}
\end{equation}
This piecewise-linear construction provides a numerical
reference to the continuous boundary-derived direction.
Importantly, it does not depend on the bandwidth $b$,
and thus serves as a bandwidth-independent reference for
evaluating the finite-bandwidth expansion direction.

To construct the reference set, we identify queries with at
least one adjacent sign-changing pair in the ordered gallery
margins and randomly sample 128 of them
(seed 20261107) to form a fixed reference subset
$\mathcal Q_{\mathrm{ref}}$.
An interpolated reference direction is therefore available
for every query in $\mathcal Q_{\mathrm{ref}}$.

We evaluate the finite-bandwidth estimator from two
complementary aspects: availability and directional fidelity.
For availability, we measure query-level band coverage on
$\mathcal Q_{\mathrm{ref}}$, defined as the fraction of queries
whose galleries contain at least one candidate satisfying
$|m_i|<b$.
For directional fidelity, we measure cosine similarity between
the finite-bandwidth estimate and the interpolated reference
direction. To ensure a consistent comparison across bandwidths,
we use a fixed common subset
$\mathcal Q_{\mathrm{common}}\subseteq\mathcal Q_{\mathrm{ref}}$,
containing the 23 queries for which valid finite-bandwidth
directions are available at every tested bandwidth.

\begin{table}[!htbp]
\centering
\caption{Finite-bandwidth sensitivity on the Oxford route
at a target gallery spacing of $0.5\,\mathrm m$.}
\label{tab:app-bandwidth-sweep}
\small
\setlength{\tabcolsep}{3.5pt}
\begin{tabular}{rccc}
\toprule
& Band coverage (\%)
& \multicolumn{2}{c}{Directional agreement} \\
\cmidrule(lr){2-2}
\cmidrule(lr){3-4}
$b$
& \shortstack{$\mathcal Q_{\mathrm{ref}}$}
& $\operatorname{Mean}[\cos(\widehat g_{\theta,b}^{\mathrm{exp}},
g_{\theta,\mathrm{ref}}^{\mathrm{exp}})]$
& $\operatorname{Std}[\cos(\widehat g_{\theta,b}^{\mathrm{exp}},
g_{\theta,\mathrm{ref}}^{\mathrm{exp}})]$ \\
\midrule
0.0025 & 17.97 & 0.894 & 0.114 \\
0.0050 & 32.81 & 0.918 & 0.092 \\
0.0100 & 45.31 & 0.919 & 0.087 \\
0.0200 & 67.19 & 0.935 & \textbf{0.055} \\
0.0500 & 91.41 & \textbf{0.939} & 0.056 \\
0.1000 & 100.00 & 0.926 & 0.082 \\
0.2000 & 100.00 & 0.883 & 0.113 \\
0.3000 & 100.00 & 0.871 & 0.119 \\
\bottomrule
\end{tabular}
\end{table}

The results reveal a trade-off between estimator availability
and directional fidelity.
Small bandwidths yield limited query coverage and substantial
across-query variability in directional agreement, suggesting
that sparse band occupancy may limit the reliability of the
direction estimate.
Increasing the bandwidth initially improves coverage and
directional consistency.
However, overly wide bands yield lower mean directional
agreement and greater across-query variability despite high
coverage.

We further examine the bandwidth sensitivity in a two-dimensional
hypothesis space. Using the first 16 test queries, we uniformly
discretize the square task-defined acceptable region $G$ with a
fixed $17\times17$ grid and estimate the finite-bandwidth
expansion direction. We evaluate its directional agreement
against a denser $129\times129$ piecewise-linear (PL) reference
constructed over the same region.
We report the mean number of grid points within the narrow band and the mean and standard deviation of the cosine similarity.
As shown in Table~\ref{tab:app-bandwidth-2d}, we observe a
similar trade-off: increasing the bandwidth initially improves
directional agreement, but overly wide bands lead to reduced
alignment despite increased band occupancy.

\begin{table}[!htbp]
\centering
\caption{Bandwidth sensitivity on the two-dimensional
hypothesis grid.}
\label{tab:app-bandwidth-2d}
\small
\setlength{\tabcolsep}{5pt}
\begin{tabular}{rccc}
\toprule
& Band Points 
& \multicolumn{2}{c}{Directional agreement} \\
\cmidrule(lr){2-2}
\cmidrule(lr){3-4}
$b$
& $\operatorname{Mean}[N_b]$
& $\operatorname{Mean}[\cos(\widehat g_{\theta,b}^{\mathrm{exp}},
g_{\theta,\mathrm{ref}}^{\mathrm{exp}})]$
& $\operatorname{Std}[\cos(\widehat g_{\theta,b}^{\mathrm{exp}},
g_{\theta,\mathrm{ref}}^{\mathrm{exp}})]$ \\
\midrule
0.0025 & 3.38   & 0.8953 & 0.0702 \\
0.0050 & 6.19   & 0.9386 & 0.0326 \\
0.0100 & 13.56  & 0.9637 & 0.0177 \\
0.0200 & 29.06  & 0.9775 & 0.0096 \\
0.0500 & 68.44  & \textbf{0.9828} & \textbf{0.0078} \\
0.1000 & 124.19 & 0.9799 & 0.0098 \\
0.2000 & 185.75 & 0.9684 & 0.0206 \\
0.3000 & 195.81 & 0.9641 & 0.0238 \\
\bottomrule
\end{tabular}
\end{table}

In practice, the estimator in
Eq.~\eqref{eq:coarea_discrete_estimator} and the resulting
utilities can be evaluated efficiently using automatic
differentiation \citep{baydin2018automatic}.
All candidate utilities are computed jointly along the
expansion direction, avoiding separate backward passes
for individual candidates and explicit Jacobian construction.

\subsection{Discrete Approximation of the Global Hardest Hypothesis}
\label{app:hardest-approximation}
The formulation in Section~\ref{sec:formation_expansion} involves two distinct
operations: local integration over the task-defined acceptable
region $G$ and identification of the global strongest unacceptable
hypothesis over $\mathcal{Y}\setminus G$. The former is relatively
manageable, since $G$ is determined by the ground-truth location
and task tolerance and can therefore be directly discretized.
For example, our 2D experiments use a modest $17\times17$ grid
to sample the acceptable region. In contrast, identifying
$
h_\theta=\arg\max_{z\in\mathcal{Y}\setminus G}
F_\theta(x,z)
$
requires a global search over the unacceptable hypothesis space,
which can become computationally expensive, particularly in
multi-dimensional settings.

In practice, we adopt coarse-to-fine search as an approximate solver of the same maximization problem. Importantly, it retains a single competitive
reference rather than aggregating multiple top-hard candidates,
whose parameter-gradient directions can be heterogeneous.
Thus, even when the exact maximizer is not recovered, the
approximation preserves the single-competitor structure of the
theoretical formulation without introducing additional directional
mixing among candidate hardest hypotheses.

Table~\ref{tab:hardest_search_comparison} evaluates this trade-off.
In the Zurich 2D setting, exhaustive high-resolution search requires
45,612 sampled points per query. Coarse-to-fine search achieves
71.88\% reference agreement with only 3,105 points, approximately
14.7$\times$ fewer than exhaustive search and substantially
higher agreement than direct global search under a comparable
budget (34.38\%). 
These results show that the global competitive
reference can be effectively approximated without exhaustive
enumeration, providing a practical realization of the theoretical formulation.


\begin{table}[htbp]
    \centering
    \caption{
        Reference agreement and average search cost under
        different discrete search strategies. High-resolution
        global search serves as the reference in each setting.
    }
    \label{tab:hardest_search_comparison}
    \footnotesize
    \setlength{\tabcolsep}{3.5pt}
    \renewcommand{\arraystretch}{1.12}
    \begin{tabular}{@{}p{0.48\linewidth}rr@{}}
        \toprule
        Search Strategy
        & \shortstack{Reference\\Agreement (\%)}
        & \shortstack{Avg. Points\\per Query} \\
        \midrule
        \multicolumn{3}{@{}l}{\textit{Oxford RobotCar (1D)}} \\
        \addlinespace[2pt]
        Global (0.5\,m, reference)
            & 100.00 & 2,803 \\
        Global (1.0\,m)
            & 45.31 & 1,739 \\
        Global (2.0\,m)
            & 25.00 & 980 \\
        Global (5.0\,m)
            & 11.72 & 436 \\
        Global (10.0\,m)
            & 5.47 & 224 \\
        \midrule
        \multicolumn{3}{@{}l}{\textit{Zurich (2D)}} \\
        \addlinespace[2pt]
        Global (overlap = 0.875, reference)
            & 100.00 & 45,612 \\
        Global (overlap = 0.5)
            & 34.38 & 2,835 \\
        Global (overlap = 0.25)
            & 18.75 & 1,302 \\
        Global (overlap = 0)
            & 6.25 & 682 \\
        \addlinespace[2pt]
        Coarse-to-fine (coarse overlap = 0.5)
            & 71.88 & 3,105.25 \\
        Coarse-to-fine (coarse overlap = 0.25)
            & 50.00 & 1,567.56 \\
        Coarse-to-fine (coarse overlap = 0)
            & 34.38 & 954.00 \\
        \bottomrule
    \end{tabular}
\end{table}

\subsection{Policy-Dependent Evolution of the Active Competitor}

Mathematically, the strongest unacceptable hypothesis is a dynamic
object that varies with the model parameters:
$h_\theta=\arg\max_{z\notin G}F_\theta(x,z)$.
As the parameters are updated from $\theta_t$ to $\theta_{t+1}$,
$h_{\theta_t}\neq h_{\theta_{t+1}}$ may occur frequently in practice.
To examine how the active competitor evolves along optimization trajectories, we conduct an empirical audit on the Oxford RobotCar 0.5\,m route. We randomly sample 50 queries and perform 25 adaptive update steps for each, with a step size of $\eta=10^{-4}$. 
After each update, we re-evaluate the score landscape to track changes in the identity of the strongest unacceptable hypothesis.

Regarding the policies settings of optimization, we reuse the update policies defined in Appendix~\ref{app:boundary-deformation-visualization},
including the hardness-aligned allocation (H), task-utility-aligned
allocation (A), reversed-utility allocation (R), task-gradient
direction (O), and its opposite ($O_{\mathrm{neg}}$).
We additionally include $\mathrm M_\star$, the formation
direction $\nabla_\theta m_\theta^\star$ introduced in
Section~\ref{sec:formation_expansion} and Appendix~\ref{app:formation},
Proposition~\ref{prop:formation-envelope}.

As shown in Table~\ref{tab:app-competitor-switching}, the
optimization directions associated with $\mathrm O$ and
$\mathrm M^\star$ more frequently alter the relative ranking
among leading unacceptable hypotheses, causing the identity of
the strongest competitor to switch. Notably, such competitor
switching occurs in both the formation and expansion regimes,
despite their different geometric optimization mechanisms.
In contrast, $\mathrm H$, $\mathrm A$, and $\mathrm R$ induce
substantially fewer switches, whereas $\mathrm O_{\mathrm{neg}}$
exhibits no switching within its observed interval and
terminates early when the winning component becomes empty.
Since $\mathrm O_{\mathrm{neg}}$ uses the reverse optimization
direction of $\mathrm O$, this observation provides a
counter-directional validation of the positive expansion effect
of $\mathrm O$.

\begin{table}[!htbp]
    \centering
    \caption{
        Strongest-unacceptable-hypothesis switching over
        25-step trajectories.
        ``Rate'' denotes the fraction of observed transitions
        with a competitor switch; ``Queries'' counts trajectories
        with at least one switch. Complete trajectories have
        1,250 observed transitions, while $\mathrm O_{\mathrm{neg}}$
        has 1,226 due to early stopping.
    }
    \label{tab:app-competitor-switching}
    \small
    \setlength{\tabcolsep}{6pt}
    \begin{tabular}{@{}p{6.0cm}rr@{}}
        \toprule
        Policy / update direction
        & Rate (\%) & Queries \\
        \midrule
        H: Hardness-aligned comparison allocation
        & 0.64 & 8 \\

        A: Task-utility-aligned comparison allocation
        & 6.88 & 13 \\

        R: Reversed task-utility allocation
        & 0.40 & 5 \\

        $\mathrm O$: Expansion ascent
        ($\nabla_\theta W_\theta$)
        & 26.24 & 28 \\

        $\mathrm M^\star$: Formation ascent
        ($\nabla_\theta m_\theta^\star$)
        & 25.28 & 28 \\

        $\mathrm O_{\mathrm{neg}}$: Opposite expansion direction
        ($-\nabla_\theta W_\theta$)
        & 0.00 & 0 \\
        \bottomrule
    \end{tabular}
\end{table}

These results indicate that the evolution of the competitive
structure exhibits clear optimization-policy dependence.
More importantly, this finding complements our analysis of
directional heterogeneity in Hard Mining presented in the main
text: the latter shows that, even at a fixed model state,
comparisons with similar hardness can correspond to
substantially different parameter optimization directions;
the present experiment further reveals that, even after the
current hardest competitor has been identified, its identity
may change as the model parameters are updated. Together,
these findings indicate that hardness-based selection faces
not only the issue of directional relevance but also the
dynamic evolution of competing hypotheses during optimization.
This leads us to reconsider Hard Mining: it is not merely a
static hard-sample selection problem, but rather a dynamic
selection problem coupled with parameter optimization.

\subsection{Finite-Step Effects of Update Directions on Winning-Region Expansion}
\label{app:vpr-multistep-statistics}

The first-order task-utility analysis characterizes how
different parameter-space update directions affect the
winning-region measure. We further examine how these
directional effects manifest over finite parameter
displacements by comparing the regional responses induced
by different update policies. For each policy, the update
direction $v$ is computed at a common initial state
$\theta_0$ and held fixed, with the winning-region measure
evaluated at $\theta_k=\theta_0+k\eta v$.
Thus, the step index $k$ represents cumulative displacement
along the initial direction. Table~\ref{tab:app-vpr-multistep}
reports the paired-query statistics at 5 and 25 steps
in the VPR setting with InfoNCE loss.

The task-gradient direction produces the largest median
increase in winning-region measure at both displacement
scales, reaching $17.3\%$ and $79.4\%$, respectively.
In contrast, reversed-utility allocation yields negative
median changes of $-1.4\%$ and $-4.1\%$.
This contrast shows that the directional differences
associated with task utility remain observable over
finite displacements. Utility-aligned and hardness-aligned
allocations both produce positive median gains, with
nearly identical results at 5 steps ($12.0\%$ versus
$11.9\%$) and a slightly higher gain for hardness
alignment at 25 steps ($63.6\%$ versus $62.3\%$).

These results illustrate that the first-order task-utility
analysis provides a meaningful reference for understanding
the qualitative regional response to parameter updates,
while the finer ordering between allocation policies
can vary over larger displacements. The interquartile
ranges also widen in absolute terms as the displacement
increases, reflecting a broader distribution of regional
changes across queries. These VPR statistics complement
the Zurich trajectory in
Figure~\ref{fig:e2_multistep_trajectory}, providing
additional evidence of the finite-displacement behavior
on a different score landscape.

\begin{table}[!htbp]
    \centering
    \caption{
        Finite-displacement changes in the VPR winning-region
        measure at InfoNCE loss.
        For each policy, the direction $v$ is computed at
        $\theta_0$ and held fixed, with step $k$ denoting
        $\theta_k=\theta_0+k\eta v$.
        Entries report the median relative percentage change
        across paired queries, with $[Q_1,Q_3]$ in brackets.
    }
    \label{tab:app-vpr-multistep}
    \small
    \setlength{\tabcolsep}{4pt}
    \begin{tabular}{@{}lcc@{}}
        \toprule
        Update policy & 5 steps & 25 steps \\
        \midrule
        Task gradient
        & $+17.3\;[+8.4,+50.6]$
        & $+79.4\;[+33.5,+164.5]$ \\
        Utility aligned
        & $+12.0\;[+5.8,+40.0]$
        & $+62.3\;[+28.1,+124.7]$ \\
        Hardness aligned
        & $+11.9\;[+5.8,+38.8]$
        & $+63.6\;[+29.4,+131.1]$ \\
        Utility reversed
        & $-1.4\;[-3.9,+1.0]$
        & $-4.1\;[-15.5,+3.8]$ \\
        \bottomrule
    \end{tabular}
\end{table}

\subsection{Continuation Training: Linking Winning-Region Growth to Recall@1}
\label{app:vpr-continuation-details}

The geometric framework connects parameter-space updates to
winning-region variation, while the finite-candidate analysis
relates winning-region extent to task performance. We examine
how these relationships manifest during VPR continuation
training by jointly tracking the evolution of winning-region
width and finite-gallery Recall@1. Starting from a common
checkpoint, we compare the task-gradient branch with an
InfoNCE baseline using standard weighting over 64 randomly
sampled comparisons.


To characterize the geometric response, we track the
winning-region measure $W_\theta$ during continuation
training. In the one-dimensional VPR gallery, $W_\theta$
is instantiated as the physical width of the connected
winning interval containing the GT-aligned gallery position.
The interval is defined relative to the strongest
task-unacceptable gallery hypothesis, with its boundaries
determined by linear interpolation between adjacent gallery
positions. We set $W_\theta=0$ when the GT-aligned position
is not winning. 
Retrieval performance is evaluated using gallery spacings
of 5\,m and 10\,m, corresponding to the higher and lower
candidate budgets in Table~\ref{tab:candidate_budget_settings},
respectively.

As shown in Table~\ref{tab:app-vpr-training-trajectory},
both branches start from the same mean winning width of
$6.98$\,m. By epoch 10, the task-gradient branch increases
the mean width by $7.22\%$, accompanied by Recall@1 gains
of $2.57$ and $4.47$ percentage points at the two gallery
intervals. In contrast, the InfoNCE baseline decreases
the mean width by $2.65\%$, with corresponding Recall@1
changes of $-0.60$ and $-0.37$ percentage points.
The same directional trends are already visible
at epoch 5 and persist through epoch 10.

The consistent changes in winning width and retrieval
performance provide empirical support for the task relevance
of winning-region geometry. In particular, the results
illustrate how task-directed updates can be associated
with both greater local competitive coverage and improved
finite-gallery selection, consistent with the geometric
and finite-candidate analyses in the main text.

\begin{table}[!htbp]
    \centering
    \caption{
    Evolution of winning-region measure and finite-gallery
    Recall@1 during VPR continuation training.
    }
    \label{tab:app-vpr-training-trajectory}
    \small
    \setlength{\tabcolsep}{3.5pt}
    \begin{tabular}{@{}llrrrr@{}}
        \toprule
        Training branch
        & Checkpoint
        & $\Delta\overline W_\theta$ (\%)
        & Mean $W_\theta$ (m)
        & R@1, 5\,m (\%)
        & R@1, 10\,m (\%) \\
        \midrule
        Shared baseline
        & Epoch 0
        & $0.00$
        & $6.98\pm6.47$
        & 88.61 & 83.54 \\
        \midrule
        \multirow{2}{*}{Task gradient}
        & Epoch 5
        & $\mathbf{+4.03}$
        & $7.26\pm6.16$
        & 90.49 & 86.87 \\
        & Epoch 10
        & $\mathbf{+7.22}$
        & $7.49\pm6.00$
        & 91.18 & 88.01 \\
        \addlinespace[2pt]
        \multirow{2}{*}{InfoNCE}
        & Epoch 5
        & $-2.34$
        & $6.82\pm6.24$
        & 88.51 & 83.33 \\
        & Epoch 10
        & $-2.65$
        & $6.80\pm6.23$
        & 88.01 & 83.17 \\
        \bottomrule
    \end{tabular}
\end{table}

\subsection{Robustness Across Random Seeds}
This subsection presents continuation training experiments conducted across multiple random seeds for each task (seeds 20260826--20260828 for UAV localization and 42--44 for VPR), aimed at investigating whether the geometric advantages of task-oriented optimization persist across different random initializations and whether they translate into improved localization performance under finite candidate budgets.

\begin{table}[!htbp]
\centering
\caption{Recall thresholds and candidate spacings for the two
candidate budgets.}
\label{tab:candidate_budget_settings}
\small
\begin{tabular}{llcc}
\toprule
Task / dataset & Candidate budget
& \shortstack{Recall threshold (m)}
& \shortstack{Candidate spacing (m)} \\
\midrule
VPR / Oxford & Higher $B$ & $10$ & 5 \\
VPR / Oxford & Lower $B$  & $10$ & 10 \\
\addlinespace[2pt]
UAV / Zurich & Higher $B$ & 62.37 & 56.70 \\
UAV / Zurich & Lower $B$  & 62.37 & 84.91 \\
\bottomrule
\end{tabular}
\par\smallskip
\begin{minipage}{\linewidth}
\footnotesize
For Zurich, each gallery candidate is associated
with a square image patch cropped from the reference aerial
imagery, covering approximately $113.60\,\mathrm{m}
\times 113.60\,\mathrm{m}$ on the ground.
The recall threshold is set to 1.1 times the
pixel-quantized half-side length
($1.1\times56.70=62.37$\,m).
Candidate spacings of 56.70\,m and 84.91\,m correspond to
nominal patch overlaps of 50\% and 25\%, respectively;
spacings are quantized to integer pixels.
\end{minipage}
\end{table}

As shown in Table~\ref{tab:candidate_budget_settings},
The recall threshold defines the task-specific tolerance,
i.e., the acceptable region $\mathcal G$ around the ground-truth
location, while candidate spacing controls how densely
this region is sampled by the finite candidate set $\mathcal C_B$
defined in Section~\ref{sec:why_region_matters}. With the
tolerance fixed, a higher candidate budget $B$ provides
denser coverage of the hypothesis space, increasing the
opportunity for the gallery to contain a candidate within
the winning region $\mathcal R_\theta \subseteq\mathcal G$
(cf. Eq.~\eqref{eq:hit_probability}). Conversely,
the lower-budget setting tests whether the learned winning
region remains sufficiently extensive to be captured under
coarser candidate sampling. This directly connects the
evaluation to the task-defined tolerance formulation in
Section~\ref{sec:introduction}: correctness is determined by whether
the selected hypothesis $\hat y_B$ falls within $\mathcal G$,
rather than requiring an exact match to the ground truth.

\begin{table}[!htbp]
    \centering
    \caption{Multi-seed continuation results on Zurich and Oxford.
$\Delta W$ denotes the percentage change in mean winning-region measure
relative to the initial model.
Results are reported as mean $\pm$ standard deviation
across three random seeds.
    }
    \label{tab:app-continuation-multiseed}
    \small
    \setlength{\tabcolsep}{4pt}
    \begin{tabular}{llccc}
        \toprule
        Task / dataset & Optimization Direction
        & \shortstack{Mean $\Delta W$\\(\%)}
        & \shortstack{R@1 (\%)\\Higher $B$}
        & \shortstack{R@1 (\%)\\Lower $B$} \\
        \midrule
        \multirow{2}{*}{UAV / Zurich}
        & Hardness-aligned InfoNCE & $+2.35 \pm 0.36$ & $86.19 \pm 0.00$ & $64.44 \pm 0.00$ \\
        & Task gradient & $\mathbf{+5.07 \pm 0.38}$
        & $\mathbf{88.28 \pm 0.00}$ & $\mathbf{67.78 \pm 0.00}$ \\
        \midrule
        \multirow{2}{*}{VPR / Oxford}
        & Hardness-aligned InfoNCE & $-6.11 \pm 3.13$ & $86.06 \pm 1.94$ & $81.38 \pm 1.67$ \\
        & Task gradient & $\mathbf{+6.64 \pm 1.12}$
        & $\mathbf{89.41 \pm 1.53}$ & $\mathbf{85.70 \pm 2.24}$ \\
        \bottomrule
    \end{tabular}
    \par\smallskip
    \begin{minipage}{\linewidth}
    \footnotesize
    \textit{Note.} Although UAV Recall@1 is identical across seeds,
    both $\Delta W$ and the learned model weights vary.
    \end{minipage}
\end{table}

As shown in Table~\ref{tab:app-continuation-multiseed}, the multi-seed results show that task-gradient optimization consistently achieves positive mean winning-region growth across both datasets, whereas hardness-aligned InfoNCE exhibits negative mean growth on Oxford with substantially larger seed-to-seed variability.
This comparison demonstrates that task-oriented gradient optimization can lead to a more stable increase in the upper limit of capability.
Moreover, task-gradient optimization achieves higher Recall@1 under both candidate budgets, showing that the benefits of winning-region expansion persist across different candidate sampling densities.

\subsection{Task-Tolerance-Based Supervision vs. Geometry-Guided Optimization}
Since the task-defined tolerance, i.e., the acceptable region $\mathcal G$, specifies which
hypotheses should be considered correct, a natural question is whether
task tolerance can be directly incorporated into conventional
contrastive objectives by treating all hypotheses within
$\mathcal G$ as positives, thereby encoding task-specific prior knowledge
into the supervision signal. In this subsection, we compare this form
of task-defined supervision with our geometry-guided optimization.

\paragraph{The winning region is not equivalent to the acceptable region.}
The task-defined acceptable region $\mathcal G$ and the model-induced
winning region $\mathcal R_\theta$ are two distinct objects.

\begin{itemize}
    \item $\mathcal G$ is predefined by the task evaluation criterion
    and indicates which candidates are acceptable in terms of the task.
    \item $\mathcal R_\theta$ is determined by the current score landscape
    and indicates which candidates within $\mathcal G$ can defeat all
    competitors outside the acceptable region.
\end{itemize}

Therefore, $\mathcal R_\theta \subseteq \mathcal G$.
Ideally, we hope that the model can make the entire acceptable region
gain a competitive advantage, achieving
$\mathcal R_\theta = \mathcal G$.

\paragraph{Prior-based supervision vs.\ geometry-guided optimization.}
Task tolerance defines what is correct, but does not prescribe how the
model should realize it in its score landscape.
Previous methods~\citep{ji2025game4loc,zhu2021vigor} directly treat candidates within $\mathcal G$ as
positives. Such supervision may enhance the responses around the GT
neighborhood and even broaden the local peak.
However, after being propagated through parameter updates with shared
parameters, this local supervision may produce unintended globally
coupled landscape deformations, such as elevating spurious competitive
peaks outside the acceptable region. In other words,
$\text{Local target enhancement} \not\Rightarrow \text{Global winning-region expansion}$.

To instantiate the task-tolerance-based baselines, we use the same
task-defined acceptable region $\mathcal G$ to construct the supervision.
Standard InfoNCE uses the ground-truth candidate as its single positive.
For tolerance-aware InfoNCE, candidates within the task-defined
acceptable region $\mathcal G$ form the positive pool.
Specifically, for $P=1$, one positive candidate is randomly sampled
from $\mathcal G$ for each query; for $P=8$, eight positive candidates
are used per query.
Candidates outside $\mathcal G$ are treated as negatives.
We further evaluate Multi-Similarity (MS) loss~\citep{wang2019multisimilarity} with $P=8$, which introduces
pair-dependent weighting over positive and negative pairs, either without
mining or with its standard pair-mining strategy enabled.
All variants are evaluated after 10 epochs of continued training under
the higher and lower candidate-budget settings in
Table~\ref{tab:candidate_budget_settings}.

\begin{figure}[!htbp]
    \centering
    \includegraphics[width=\linewidth]{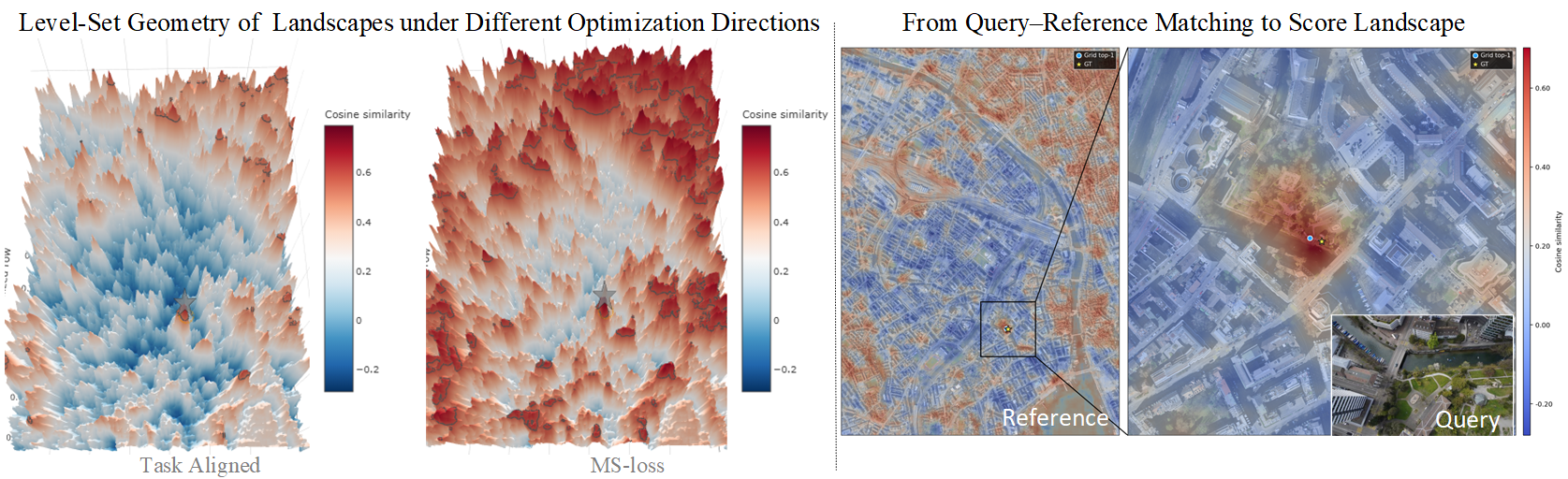}
    \caption{Visualization of the learned score landscapes.
    In the left figure, we plot the level sets at 75 \% of the height of the GT peak. Although the GT-centered peaks have comparable widths, MS-loss induces a substantially larger high-response area outside the acceptable region ( 0.78\% vs. 12.19\% of the evaluated landscape).
    }
    \label{fig:landscape_task_ms}
\end{figure}

As shown in Tables~\ref{tab:grid_recall_r1} and~\ref{tab:delta_w_uav_vpr}, increasingly structured tolerance-based supervision does not necessarily lead to a larger winning region. Instead, stronger pair-level weighting and selection constraints are associated with greater winning-region contraction, particularly for MS loss with hard mining. Nevertheless, tolerance-aware supervision can sometimes improve Recall@1 under sparse candidate sampling, as observed for tolerance-aware InfoNCE with $P=1$ on Zurich (67.92\% vs.\ 67.78\% for our method under the lower candidate budget). Such gains, however, are inconsistent across datasets and disappear with denser candidate sampling. One possible explanation is that off-target competitive peaks induced by local supervision may remain unobserved under sparse candidate sampling but become exposed as the candidate set becomes denser. We provide a qualitative visualization in Fig.~\ref{fig:landscape_task_ms}.

In contrast, the task-directed update directly determines the parameter
update direction through the gradient of the winning-region measure
$W_\theta=\mu(\mathcal R_\theta)$.
Through the competitive margin $m_\theta(y)$, this gradient simultaneously
takes into account changes in the competitive boundary within
$\mathcal G$ and the influence of the strongest competitor outside
$\mathcal G$, thereby making the optimization direction directly
correspond to the first-order expansion of $\mathcal R_\theta$.
Tables~\ref{tab:grid_recall_r1} and~\ref{tab:delta_w_uav_vpr} show that
this optimization direction derived directly from the definition achieves
more stable expansion of the winning region and improves Recall@1 across all evaluated candidate budgets on both datasets.

\begin{table*}[!htbp]
\centering
\caption{
Recall@1 (\%, mean $\pm$ std) after continued training
under the candidate-budget settings in
Table~\ref{tab:candidate_budget_settings}.
}
\label{tab:grid_recall_r1}
\footnotesize
\setlength{\tabcolsep}{2.5pt}
\resizebox{\linewidth}{!}{%
\begin{tabular}{llcccccc}
\toprule
\multirow{2}{*}{Dataset}
& \multirow{2}{*}{\shortstack{Candidate\\budget}}
& \multirow{2}{*}{\shortstack{Task-directed\\($P=1$)}}
& \multirow{2}{*}{\shortstack{InfoNCE\\($P=1$)}}
& \multicolumn{4}{c}{Task-tolerance-based supervision} \\
\cmidrule(lr){5-8}
& & & & \shortstack{InfoNCE\\($P=1$)} & \shortstack{InfoNCE\\($P=8$)}
    & \shortstack{MS w/o mining\\($P=8$)} & \shortstack{MS w/ mining\\($P=8$)} \\
\midrule
\multirow{2}{*}{Zurich}
& Higher $B$ & $\mathbf{88.28 \pm 0.00}$ & $86.19 \pm 0.00$
       & $85.22 \pm 0.24$ & $85.50 \pm 0.24$
       & $85.50 \pm 0.24$ & $83.40 \pm 0.48$ \\
& Lower $B$ & $67.78 \pm 0.00$ & $64.44 \pm 0.00$
       & $\mathbf{67.92 \pm 0.48}$ & $67.64 \pm 0.24$
       & $67.36 \pm 0.00$ & $67.22 \pm 0.87$ \\
\midrule
\multirow{2}{*}{Oxford}
& Higher $B$ & $\mathbf{89.41 \pm 1.53}$ & $86.06 \pm 1.94$
     & $85.25 \pm 2.07$ & $85.13 \pm 1.82$
     & $84.99 \pm 2.14$ & $80.89 \pm 2.17$ \\
& Lower $B$ & $\mathbf{85.70 \pm 2.24}$ & $81.38 \pm 1.67$
     & $80.32 \pm 2.04$ & $80.31 \pm 1.90$
     & $80.03 \pm 1.86$ & $75.17 \pm 1.17$ \\
\bottomrule
\end{tabular}
}
\end{table*}

\begin{table*}[!htbp]
\centering
\caption{Winning-region change comparison between task-directed expansion and task-tolerance-based supervision.
$\Delta W$ (\%, mean $\pm$ std) reports the percentage change in mean winning-region measure relative to the initial checkpoint.
}
\label{tab:delta_w_uav_vpr}
\footnotesize
\setlength{\tabcolsep}{2.5pt}
\begin{tabular}{@{}lcccccc@{}}
\toprule
\multirow{2}{*}{Dataset}
& \multirow{2}{*}{\shortstack{Task-directed\\($P=1$)}}
& \multirow{2}{*}{\shortstack{InfoNCE\\($P=1$)}}
& \multicolumn{4}{c}{Task-tolerance-based supervision baselines} \\
\cmidrule(lr){4-7}
& & & \shortstack{InfoNCE\\($P=1$)} & \shortstack{InfoNCE\\($P=8$)}
    & \shortstack{MS w/o mining\\($P=8$)} & \shortstack{MS w/ mining\\($P=8$)} \\
\midrule
Zurich
  & $\mathbf{+5.07 \pm 0.38}$ & $+2.35 \pm 0.36$
  & $-0.55 \pm 1.11$ & $-0.42 \pm 0.88$
  & $-2.24 \pm 0.24$ & $-6.85 \pm 0.82$ \\
\addlinespace[2pt]
\shortstack[l]{Oxford}
  & $\mathbf{+6.64 \pm 1.12}$ & $-6.11 \pm 3.13$
  & $-13.84 \pm 9.57$ & $-14.62 \pm 8.67$
  & $-15.37 \pm 5.23$ & $-24.17 \pm 3.78$ \\
\bottomrule
\end{tabular}
\end{table*}

\section{Extension to Dense Semantic Matching}
\label{sec:app-dense-matching}
The main paper develops the winning-region view for score-based hypothesis
selection and validates it in visual localization. Here we explore dense
semantic matching as a further application. Given two semantically related
images, each annotated source keypoint defines a matching query whose
hypotheses are candidate locations on the target feature grid. Their
similarities to the source-keypoint representation form a score landscape.
We test whether the same formation--expansion principle improves its
winning-region extent and correspondence accuracy.

\paragraph{Task adaptation.}
We use SPair-71k~\citep{min2019spair} with the public
MARCO~\citep{cuttano2026marco} checkpoint and the official splits.
For source keypoint $q_i$, let $s_\theta(q_i,y)$ be its similarity to
candidate location $y$ on the target feature grid.
Percentage of Correct Keypoints (PCK) measures how often the predicted
location lies within a specified distance of the annotated correspondence.
At PCK@.05, this tolerance is $5\%$ of $L_i$, the longer side of the
target-object bounding box, following the benchmark evaluation protocol.
The acceptable set is therefore
\begin{equation}
    \mathcal G_i
    =\left\{y:
    \lVert x(y)-x_i^{\mathrm{GT}}\rVert_2\leq0.05L_i\right\},
\end{equation}
where $x(y)$ is the image coordinate of candidate $y$ and
$x_i^{\mathrm{GT}}$ is the annotated target coordinate.
Let $h_i^\star$ and $p_i^\star$ be the highest-scoring candidates outside
and inside $\mathcal G_i$, respectively. We measure local winning extent by
\begin{equation}
    \mathcal C_{\theta,i}
    =\operatorname{CC}_{p_i^\star}
    \left\{y\in\mathcal G_i:
    s_\theta(q_i,y)>s_\theta(q_i,h_i^\star)\right\},
    \qquad
    W_{\theta,i}=\frac{|\mathcal C_{\theta,i}|}{|\mathcal G_i|}.
    \label{eq:app-dense-concise-W}
\end{equation}
Here $\operatorname{CC}_{p_i^\star}$ selects the connected part containing
$p_i^\star$ on the target grid, and $|\cdot|$ counts candidate locations.
We set $\mathcal C_{\theta,i}=\varnothing$ if $p_i^\star$ is not winning.
Thus, $W$ is a normalized local proxy for winning-region extent; it need
not include every disconnected winning region. Before formation, we increase
the margin between $p_i^\star$ and $h_i^\star$; after formation, we use the
boundary-expansion principle. PCK independently evaluates matching accuracy.

\paragraph{Controlled evidence.}
Following the controlled direction-comparison setup in
Section~\ref{sec:experiments}, we first test whether the local directional
prediction transfers to dense matching. Each matching query is evaluated
separately from the same initial model. O denotes the task direction,
H the InfoNCE hardness-based allocation, A the same comparison weights
reassigned in descending task-utility order, R the reverse assignment,
and $\mathrm O_{\mathrm{neg}}$ the opposite task direction.
Directions are normalized to give equal parameter displacement.
Table~\ref{tab:app-dense-compact-controlled} reports the one-step change
and the extent reached after 25 updates, with the score landscape and
update direction recomputed at each step.

\begin{table}[!htbp]
    \centering
    \caption{
        Winning-region response to update directions in dense matching.
        $W_k$ denotes $W$ after $k$ updates.
        Entries are means across matching queries; pp denotes percentage points.
    }
    \label{tab:app-dense-compact-controlled}
    \small
    \setlength{\tabcolsep}{7pt}
    \begin{tabular}{@{}lrr@{}}
        \toprule
        Direction & Mean $W_1-W_0$ (pp) & Mean $W_{25}$ (\%) \\
        \midrule
        O                           & $\mathbf{+1.4521}$ & $\mathbf{40.3016}$ \\
        A                           & $+0.8891$          & $33.9589$ \\
        H                           & $+0.7791$          & $33.4392$ \\
        R                           & $+0.3582$          & $23.8157$ \\
        $\mathrm O_{\mathrm{neg}}$ & $-1.3667$          & $1.8914$ \\
        \bottomrule
    \end{tabular}
    \par\smallskip
    \begin{minipage}{\linewidth}
    \footnotesize
    \textit{Evaluation details.} We compare update directions from the same
    initial model using a common step size of $\eta=3\times10^{-3}$.
    The one-step comparison uses the 97 of 100 randomly sampled matching
    queries with an initially nonempty winning region.
    The 25-step comparison uses 96 queries complete under all directions,
    as one trajectory terminates early when its winning region disappears
    under $\mathrm O_{\mathrm{neg}}$.
    \end{minipage}
\end{table}

The task direction increases local winning extent after one step, while
its opposite decreases it, consistent with the first-order prediction.
Utility-aligned allocation also improves over hardness-based allocation
using the same comparison weights, although the gap is modest.
The same empirical ordering is observed after 25 updates; this is
evidence of sustained behavior in this experiment, rather than a
general multi-step guarantee.

\paragraph{Multi-epoch continuation training.}
We next test whether the geometric benefit also appears when one model is
trained across image pairs. Starting from the same public MARCO checkpoint,
we continue training with either our formation--expansion objective or
InfoNCE for 10 epochs on the SPair-71k training split. Both update MARCO's
adapter and upsampling modules while keeping the DINOv2 backbone frozen.
InfoNCE uses the candidate nearest the annotated correspondence as its
positive and 64 uniformly sampled unacceptable candidates per query.
The unchanged initial checkpoint is reported as Baseline.

Table~\ref{tab:app-dense-compact-full} evaluates all 12,234 test image pairs.
Hard PCK uses the highest-scoring candidate as the predicted location;
Soft PCK uses MARCO's score-weighted coordinate prediction around the
score maximum. Both use the same PCK@.05 tolerance.
Each metric is averaged over keypoints within each image pair and then
over image pairs, giving each pair equal weight.

\begin{table}[!htbp]
    \centering
    \caption{
        Dense matching results on the full SPair-71k test split.
    }
    \label{tab:app-dense-compact-full}
    \small
    \setlength{\tabcolsep}{5pt}
    \begin{tabular}{@{}lccc@{}}
        \toprule
        \makecell[l]{Method}
        & \makecell{Hard PCK@.05\\(\%)}
        & \makecell{Soft PCK@.05\\(\%)}
        & \makecell{Mean $W$\\(\%)} \\
        \midrule
        Baseline & 77.34 & 77.47 & 18.44 \\
        InfoNCE  & 75.34 & 75.43 & 16.96 \\
        Ours     & \textbf{78.79} & \textbf{79.10}
                 & \textbf{25.02} \\
        \bottomrule
    \end{tabular}
\end{table}

Our objective improves Hard and Soft PCK@.05 by 1.45 and 1.63 percentage
points over the public checkpoint, while increasing normalized $W$ from
$18.44\%$ to $25.02\%$.  InfoNCE decreases both PCK and the winning
extent, suggesting that the gain is not a generic consequence of additional
training alone.  The simultaneous changes in PCK and $W$ provide preliminary
evidence that geometric optimization can benefit correspondence accuracy
when the same model is trained across image pairs.

\begin{figure}[!htbp]
    \centering
    \includegraphics[width=0.8\linewidth,height=0.46\textheight,keepaspectratio]{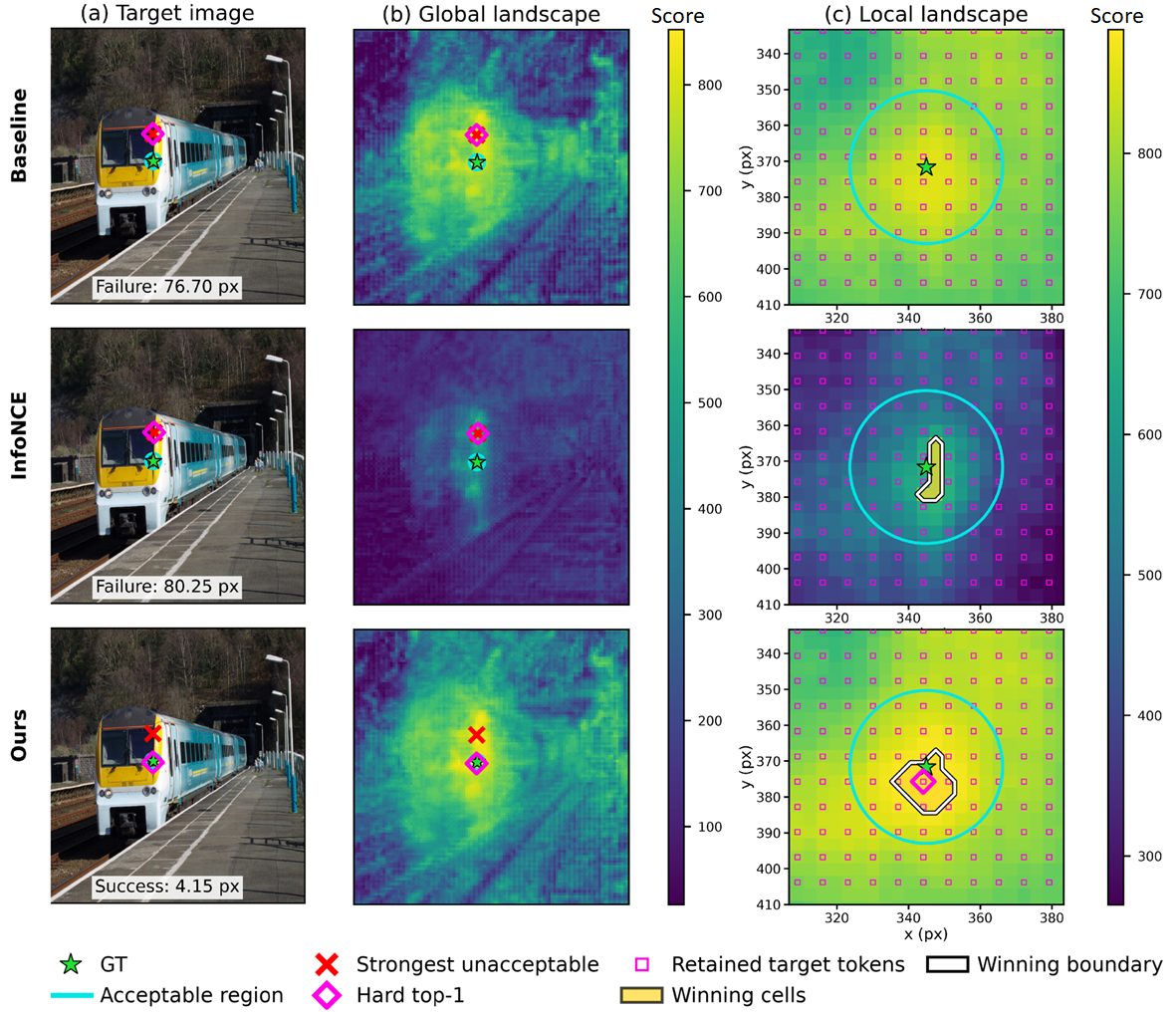}
    \caption{
        \textbf{Winning-region coverage in simulated coarse candidate search.}
        Rows show the initial checkpoint, InfoNCE, and our method.
        Columns show the target image with predictions, raw scores on the
        subsampled grid, and a local view.
        Yellow overlays indicate winning regions on the original grid;
        magenta squares mark sampled candidates, diamonds mark hard top-1
        predictions, and red crosses mark the strongest unacceptable
        full-grid candidates.
    }
    \label{fig:app-dense-compact-landscape}
\end{figure}

\paragraph{Finite candidate coverage in coarse-to-fine matching.}
Coarse-to-fine matching methods first establish correspondences on a
low-resolution grid and then refine them locally.
For example, LoFTR~\citep{sun2021loftr} establishes coarse matches at
one-eighth of the input image resolution.
Related computational constraints also motivate sampled evaluation and
iterative search in implicit matching fields such as
NeMF~\citep{hong2022neural}.
For a fixed source keypoint, coarse candidate search has the same
finite-candidate structure as two-dimensional localization:
candidate target locations sample a spatial score landscape, and
successful selection depends on whether they capture a winning region.
Its spatial extent therefore matters for obtaining a correct coarse
match from which local refinement can proceed, connecting dense matching
to the finite-candidate analysis in Section~\ref{sec:why_region_matters}.

Figure~\ref{fig:app-dense-compact-landscape} illustrates this coverage
mechanism through a controlled simulation of coarse candidate search.
We subsample the existing target feature grid with a stride of four and
repeat hard top-1 selection using unchanged model scores.
We additionally retain each model's strongest unacceptable full-grid
candidate, so that a correct match cannot result merely from omitting
a strong competitor.
For the grid offset shown, the sampled candidates miss the displayed
winning region of InfoNCE but intersect ours. The recomputed predictions
are incorrect for InfoNCE and correct for our method.
The full-grid evaluation is reported separately in
Table~\ref{tab:app-dense-compact-full}.

\paragraph{Scope.}
These results position dense semantic matching as a potential application of
the winning-region framework rather than as an exhaustive benchmark study.
They show that the same formation--expansion logic can be defined on a dense
correspondence landscape, reproduces the expected local directional behavior,
and yields compatible improvements in a shared model.  

\end{document}